\pdfoutput=1
\documentclass{article}

\usepackage[preprint]{neurips_2026}

\usepackage[utf8]{inputenc}
\usepackage[T1]{fontenc}
\usepackage{amsmath,amssymb,amsthm}
\usepackage{mathtools}
\usepackage{bm}
\usepackage{booktabs}
\usepackage{array}
\usepackage{tabularx}
\usepackage{multirow}
\usepackage{graphicx}
\usepackage{nicefrac}
\usepackage{microtype}
\usepackage{xcolor}
\usepackage{enumitem}
\usepackage{placeins}
\usepackage[colorlinks=true,citecolor=blue!55!black,linkcolor=blue!55!black,urlcolor=blue!55!black,pdftitle={FisherQuant: Trajectory-Sensitive Low-Bit Quantization for Reasoning Models},pdfauthor={Qihong Lin, Zongzuo Wang, Huabing Yan}]{hyperref}
\usepackage{url}
\newtheorem{proposition}{Proposition}

\newcommand{\E}{\mathbb{E}}
\newcommand{\Var}{\mathrm{Var}}
\newcommand{\Cov}{\mathrm{Cov}}
\newcommand{\KL}{D_{\mathrm{KL}}}
\newcommand{\Fzero}{F_0}

\newcommand{\thinkclose}{\texttt{</think>}}

\setlist[itemize]{leftmargin=1.4em,itemsep=2pt,topsep=3pt}
\setlist[enumerate]{leftmargin=1.6em,itemsep=2pt,topsep=3pt}

\title{FisherQuant: Trajectory-Sensitive Low-Bit Quantization for Reasoning Models}

\author{%
  Qihong Lin\qquad Zongzuo Wang\qquad Huabing Yan\thanks{Corresponding author.} \\
  Huawei Technologies Co., Ltd. \\
  \texttt{\{linqihong1, wangzongzuo, yanhuabing\}@huawei.com}
}

\begin{document}

\maketitle

\begin{abstract}
When reasoning models are quantized to low bit-widths, long chains of thought can collapse even when overall weight error is small: tiny rounding errors on a handful of critical weights can redirect decisions at reasoning forks. Existing methods focus on local numerical error and cannot separate harmless perturbations from errors that steer reasoning trajectories off course. We propose \textbf{FisherQuant} (FQ), an offline, rotation-free quantization framework that requires neither answer labels nor long target-domain calibration traces. Sampling multiple short responses per easy prompt and observing which weight perturbations cause competing solutions to trade probability mass yields the prompt-centered trajectory Fisher sensitivity, identifying the weights that govern reasoning forks. Whereas fixed, uncompensated online rotations (such as RHT) smear large and ordinary weights together and degrade long-chain closure rates, we adjust block scales before packing according to trajectory sensitivity, prioritizing critical weights rather than rounding small sensitive weights to zero to accommodate isolated outliers. Across identical affine 3-bit grids with zero BF16 retention, FisherQuant improves AIME accuracy over unweighted MSE search by 28.1 percentage points on Qwen3-8B and 15.0 percentage points on Qwen3.5-35B-A3B, while shortening mean response length by about 18\%. Under W4A4, adding our mixed-precision extension (FQ-H) to retain 2\% of linear weights in BF16 based on trajectory sensitivity lifts coarse single-level MXFP4 by another 6.5 percentage points. In contrast, three-level HiFloat4 with fine nested scaling requires no mixed precision: pure 4-bit alignment alone restores cross-domain accuracy close to BF16.
\end{abstract}

\section{Introduction}
\label{sec:intro}

\begin{figure}[t]
  \centering
  \includegraphics[width=\textwidth]{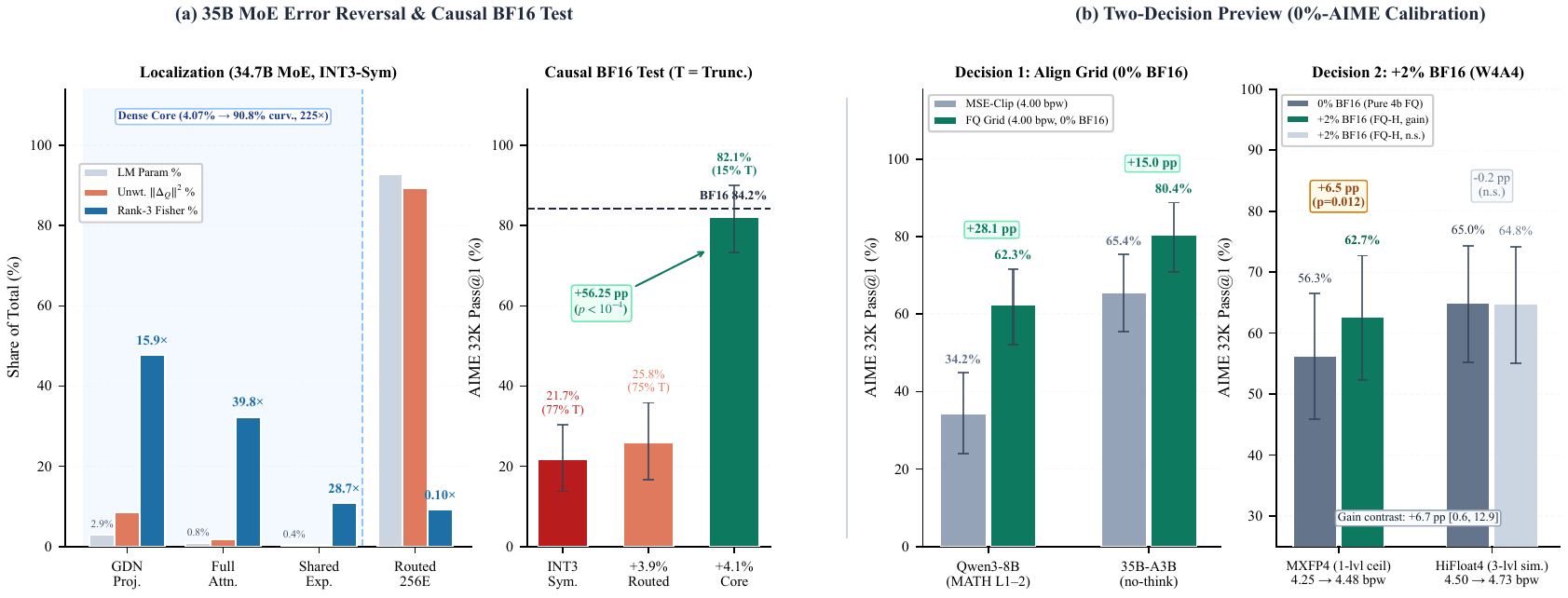}
  \caption{\textbf{Qwen3.5-35B-A3B error reversal and two-decision overview.} (a) Left: under symmetric 3-bit quantization (INT3-Sym), the 4.07\% resident dense core concentrates 90.8\% of rank-3 trajectory curvature ($225\times$ routed-expert density). Right: restoring that 4.07\% core to BF16 recovers 82.1\% AIME Pass@1 (95\% bootstrap CIs; truncation \texttt{T} drops from 76.7\% to 15.0\%), whereas restoring 3.87\% of routed weights reaches 25.8\%. (b) Zero-AIME-calibration preview: parallel grid alignment (0\% BF16) lifts 3-bit AIME accuracy by +28.1~pp on Qwen3-8B and +15.0~pp on 35B-A3B; under W4A4, keeping 2\% BF16 boosts MXFP4 (ceil) by +6.5~pp ($p=0.012$) while HiFloat4 gains nothing ($-0.2$~pp; contrast +6.7~pp).}
  \label{fig:teaser}
\end{figure}

Compressing a reasoning model~\citep{deepseek2025r1,kimi2025k15,yang2025qwen3} to 3 bits readily collapses long chains of thought. On Qwen3.5-35B-A3B, naive symmetric 3-bit quantization causes AIME accuracy to fall sharply from 84.2\% to 21.7\%, with most responses hitting the 32K length cap before finishing. If we keep roughly 4\% of weights in BF16, squared weight error favors the sparsely activated routed experts, which contain the vast majority of model parameters and error energy. Yet restoring that budget inside routed experts (even selected element-wise) barely helps. Restoring the small shared backbone traversed by every token (attention and shared-expert layers) recovers nearly the full BF16 baseline (Figure~\ref{fig:teaser}(a); exact shares and truncation rates in Section~\ref{sec:moe-loc}).

\begin{figure}[t]
  \centering
  \includegraphics[width=0.92\textwidth]{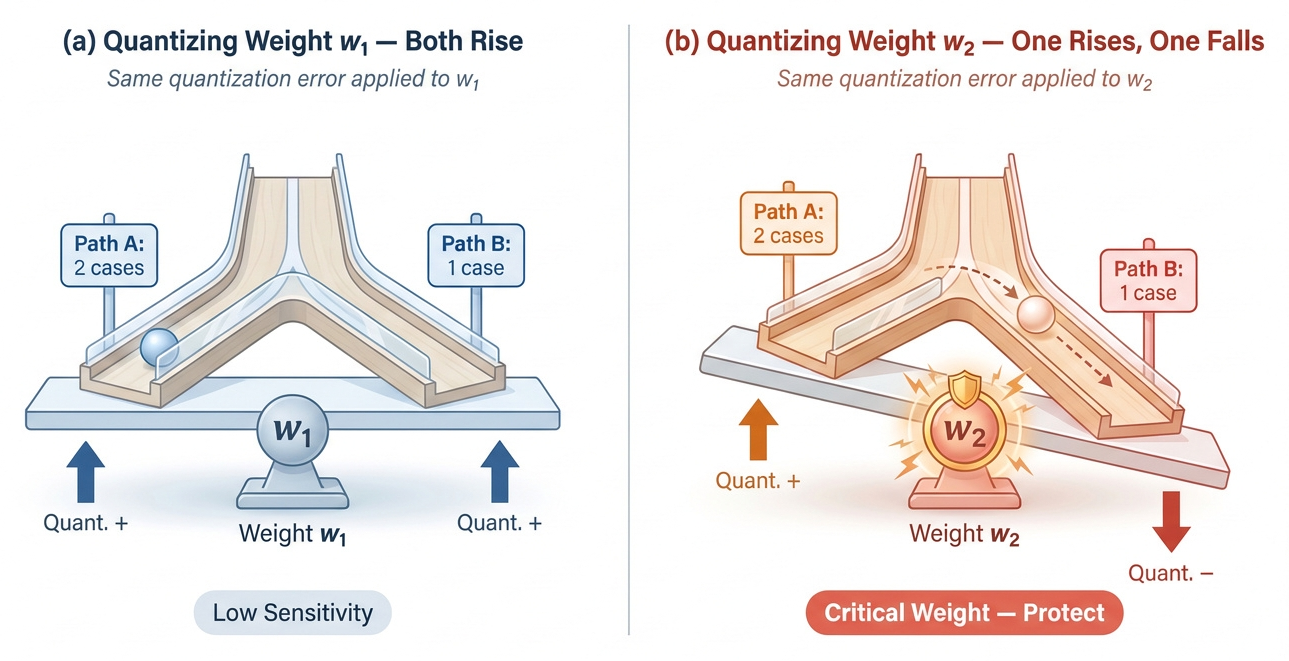}
  \caption{\textbf{Why prompt centering separates harmless from critical weights.} Given one prompt ($|2x-3|>5$) and two unlabeled candidate paths sampled from the model itself, both panels apply quantization error to two different weights. (a) Quantizing $w_1$ pushes both paths up together (\texttt{Quant.~+}), keeping the balance level and relative preference unchanged (low sensitivity). (b) Quantizing $w_2$ pushes one path up (\texttt{Quant.~+}) and the other down (\texttt{Quant.~$-$}), tilting the balance at the reasoning fork (critical weight to protect).}
  \label{fig:intuition}
\end{figure}

Why does squared error miss the weights that matter? Consider two candidate solutions to the same problem. If quantization shifts both log-probabilities by $+0.2$, the model's preference is unchanged. If one rises by $0.2$ and the other falls by $0.2$, their relative log-odds shifts by $0.4$, which can redirect the model at a reasoning fork. Identifying which weights drive such divergence requires no ground-truth answers, because our goal is to preserve the model's own relative preferences: sample multiple responses per prompt and check whether a weight perturbation shifts their log-probabilities together or pushes them apart. Subtracting the prompt mean removes the shared shift, so the remaining within-problem variance of those log-probability changes measures how strongly a weight can redirect reasoning choices; this is the prompt-centered empirical trajectory Fisher~\citep{lin2026steepest} (Figure~\ref{fig:intuition}). Weighting the 3-bit error of Qwen3.5-35B-A3B by this signal flips the ranking: the always-active shared backbone (hereafter the \emph{resident dense core}) accounts for roughly 4\% of parameters yet carries over 90\% of the weighted error, explaining the causal rescue above (Figure~\ref{fig:teaser}(a)). This also raises a sharper question: can we align the low-bit grid to trajectory sensitivity before packing and eliminate BF16 fallback weights entirely?

\textbf{FisherQuant} (FQ) and its mixed-precision extension \textbf{FisherQuant-H} (FQ-H) run entirely offline without online rotations, sequential Hessian inversion, or custom kernels, applying the trajectory signal in two steps (Figures~\ref{fig:teaser}(b) and~\ref{fig:method}):
\begin{enumerate}
  \item \textbf{Pre-pack grid alignment (FQ):} Hardware blocks share a single scale across dozens of weights~\citep{micikevicius2022fp8,rouhani2023microscaling,luo2026hifloat4}. Widening a scale to accommodate isolated outliers frequently rounds small critical weights to zero. FQ folds covariant channel rescaling into RMSNorm prior to packing and selects shared block scales in parallel to preserve critical weights.
  \item \textbf{Selective projection protection under W4A4 (FQ-H):} When both weights and activations are compressed to 4 bits, both quantization errors compound at each projection's output. A single backward pass per trajectory measures how each projection's output residual perturbs candidate solutions, targeting the BF16 protection list strictly to the few modules where hardware scaling still leaves concentrated residuals (Section~\ref{sec:format-contrast}, Figure~\ref{fig:overview}(a)).
\end{enumerate}

Existing post-training quantizers fail to separate harmless numerical errors from trajectory-steering errors. Schemes driven by input-activation Hessians, activation magnitudes, or uncentered gradients~\citep{frantar2023gptq,kim2024squeezellm,lin2024awq,xiao2023smoothquant} inspect only local statistics and ignore multi-path competition over full responses. Fixed, uncompensated online rotations (e.g., QuaRot, RHT-32~\citep{ashkboos2024quarot,castro2025quartet,shao2026blockrotation}) require custom kernels and degrade long-chain closure rates (Figure~\ref{fig:overview}(b)), while learned transforms or rotated-space inversions (FlatQuant, MR-GPTQ~\citep{egiazarian2026mrgptq,sun2025flatquant}) recover accuracy at the cost of online transforms or hour-scale offline solvers. The empirical trajectory Fisher needs only valid, loop-free short responses rather than difficulty- or length-matched traces. Calibrating 8B models on elementary math prompts (avoiding repetition loops on hard problems~\citep{lin2026stratedit}) and 35B MoE on short non-thinking (no-think) responses transfers cleanly to competition math, science, coding, and general knowledge.

Across four models and three low-bit formats, our findings follow one principle: align low-bit grids to trajectory sensitivity first, then allocate BF16 exceptions only where hardware scaling granularity leaves concentrated residual hotspots. Our main contributions are:
\begin{itemize}
  \item \textbf{Rotation-free 3-bit grid alignment (Sections~\ref{sec:prelim}--\ref{sec:exp-w3}):} On identical affine 3-bit grids with zero BF16 weights, switching solely to the trajectory Fisher objective raises AIME accuracy by 28.1~pp on Qwen3-8B ($34.2\%\to 62.3\%$) and 15.0~pp on Qwen3.5-35B-A3B ($65.4\%\to 80.4\%$, within 3.8~pp of BF16), packing over 30,000 MoE expert matrices in under 11 minutes.
  \item \textbf{Format-dependent mixed precision (Section~\ref{sec:exp-w4a4}):} Under W4A4, retaining 2\% of linear weights in BF16 lifts coarse single-level OCP MXFP4 by 6.5~pp ($56.3\%\to 62.7\%$), matching FlatQuant under matched ceil scaling (62.7\% vs.\ 64.0\%, $p=0.67$) without online rotations, custom kernels, or FlatQuant's $+1.42$~ms/tok decode overhead, while keeping truncation at 6.0\%. Three-level HiFloat4 requires no mixed precision, restoring near-BF16 cross-domain accuracy with pure 4-bit alignment alone.
  \item \textbf{Domain transfer, rollout diagnostics, and native speed (Section~\ref{sec:gen}):} Curvature from 135 elementary math prompts transfers directly to science, coding, general knowledge, and DeepSeek-R1-Distill-Llama-8B. Layerwise interventions separate recognizing a stopping point on a clean prefix from reaching it in free generation. On Apple M5 Pro with stock MLX kernels, the 2\% BF16 MXFP4 layout beats uniform W4A4 in both prefill and decode, reaching 2.63$\times$ BF16 decode throughput.
\end{itemize}

\section{Preliminaries: Trajectory Sensitivity}
\label{sec:prelim}

To make quantization aware of multi-step reasoning choices, we measure how weight perturbations alter the relative probabilities of complete responses to the same prompt. Let $p_\theta(y\mid x)=\prod_{t=1}^{|y|} p_\theta(y_t\mid x,y_{<t})$ denote the autoregressive distribution over complete responses (including sequences terminated at a finite length cap $L_{\max}<\infty$). For prompt $x_q$ and sampled response $y_{qm}$, the sequence score vector $g_{qm}=\nabla_\theta\log p_\theta(y_{qm}\mid x_q)$ sums token log-probability gradients along the full trajectory. Following the prompt-centered trajectory Fisher~\citep{lin2026steepest}, across $Q$ prompts with $M$ rollouts each ($N=QM$), the empirical trajectory Fisher is:
\begin{equation}
  \Fzero=\frac{1}{N}\sum_{q=1}^{Q}\sum_{m=1}^{M}(g_{qm}-\bar g_q)(g_{qm}-\bar g_q)^\top,\qquad \bar g_q=\frac{1}{M}\sum_{m=1}^{M} g_{qm}.
  \label{eq:f0}
\end{equation}

For any weight perturbation $d=\widehat\theta-\theta$, let $a_{qm}=g_{qm}^\top d$ denote the first-order change in log-probability of response $y_{qm}$. Within each prompt $q$, the variance of $a_{qm}$ satisfies the pairwise identity:
\begin{equation}
  d^\top \Fzero d = \frac{1}{Q}\sum_{q=1}^{Q}\left[\frac{1}{M}\sum_{m=1}^{M}(a_{qm}-\bar a_q)^2\right] = \frac{1}{Q}\sum_{q=1}^{Q}\left[\frac{1}{2M^2}\sum_{m=1}^{M}\sum_{n=1}^{M}(a_{qm}-a_{qn})^2\right].
  \label{eq:pairwise}
\end{equation}
Equation~\eqref{eq:pairwise} links prompt centering directly to reasoning choices: each term $(a_{qm}-a_{qn})^2$ equals the squared first-order shift in relative log-odds between two candidate solutions $y_{qm}$ and $y_{qn}$ to the same problem. Subtracting the prompt mean $\bar g_q$ strips out global shifts affecting all solutions equally and isolates sensitivity to trade-offs among competing paths (hence $M\ge 2$ is required, as $M=1$ gives $\Fzero=0$). Unlike uncentered token gradients~\citep{kim2024squeezellm} or input-activation Hessians~\citep{frantar2023gptq}, $\Fzero$ specifically captures within-problem competition. Because responses are sampled directly from the model's own distribution $p_\theta(\cdot\mid x)$ without ground-truth labels, the population matrix $F_{\mathrm{pop}}(\theta)$ equals the exact sequence Fisher matrix~\citep{amari1998natural}, avoiding the label-based empirical Fisher mismatch~\citep{kunstner2019empirical}.

\begin{proposition}[Local trajectory KL expansion and policy bound]
\label{prop:kl}
Under a finite length cap $L_{\max}<\infty$ and local smoothness, for any weight perturbation $d$ and bounded trajectory functional $\phi(x,y)\in[0,1]$, the population trajectory Fisher $F_{\mathrm{pop}}(\theta)=\E_x[\Cov_{y\mid x}(g)]$ satisfies (proof in Appendix~\ref{app:theory-kl}):
\begin{align}
  \E_x\,\KL\!\left(p_\theta(\cdot\mid x)\,\Vert\,p_{\theta+d}(\cdot\mid x)\right) &= \tfrac{1}{2}\,d^\top F_{\mathrm{pop}}(\theta)\,d + O(\|d\|_2^3), \label{eq:kl} \\
  \left|\E_{x,p_\theta}[\phi(x,y)] - \E_{x,p_{\theta+d}}[\phi(x,y)]\right| &\le \tfrac{1}{2}\sqrt{d^\top F_{\mathrm{pop}}(\theta)\,d} + O(\|d\|_2^{3/2}). \label{eq:bound}
\end{align}
\end{proposition}

At multi-billion-parameter scale, explicitly forming or inverting $\Fzero$ is intractable. For block-parallel grid search, we extract the top-$K$ eigenpairs $(\mu_k,u_k)$ of $\Fzero$ and form a diagonal per-parameter importance proxy $I_i$ (all 8B and 35B main experiments use $K=3$; rank ablation in Appendix~\ref{app:robustness}):
\begin{equation}
  I_i = \sum_{k=1}^{K}\mu_k u_{k,i}^2,\qquad C(A)=\sum_{i\in A} I_i d_i^2.
  \label{eq:diag-proxy}
\end{equation}
Dropping cross-parameter couplings decouples every hardware quantization block for embarrassingly parallel optimization. Equations~\eqref{eq:kl}--\eqref{eq:bound} bound local distributional drift; below we evaluate their effect on reasoning accuracy directly under full-length free generation.

\section{FisherQuant Method}
\label{sec:method}

\begin{figure}[t]
  \centering
  \includegraphics[width=\textwidth]{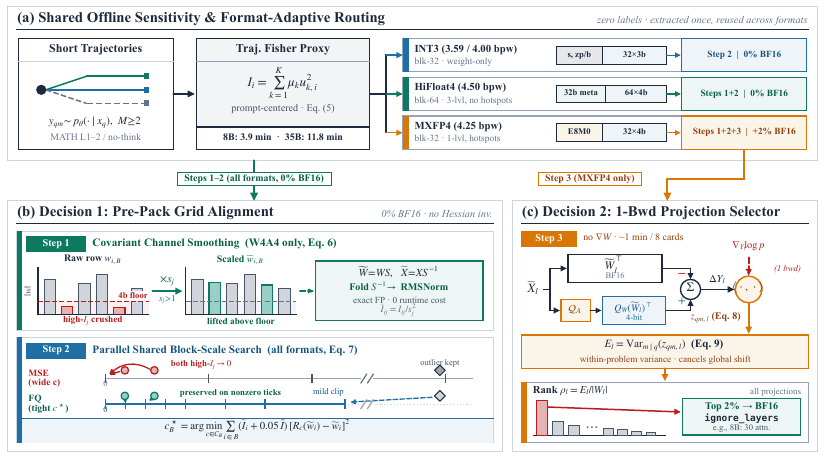}
  \caption{\textbf{FisherQuant two-decision pipeline.} (a) Reusable eigenvectors from unlabeled short trajectories ($M\ge 2$; 8B: 3.9~min MATH L1--2; 35B: 11.8~min no-think) yield curvature proxy $I_i$ (Eq.~\ref{eq:diag-proxy}) and route across INT3 (Step~2 only, 0\% BF16), HiFloat4 (Steps~1--2, 0\% BF16), and MXFP4 (Steps~1--3, +2\% BF16). (b) Decision~1 folds inverse channel scales $S^{-1}$ into RMSNorm (Eq.~\ref{eq:smooth}) and selects tight shared block scales in parallel (Eq.~\ref{eq:scale-search}). (c) Decision~2 contracts output gradients with joint weight--activation residuals (Eqs.~\ref{eq:zqml}--\ref{eq:knapsack}) in one backward pass to emit a native \texttt{ignore\_layers} list.}
  \label{fig:method}
\end{figure}

Given a pretrained BF16 model and unlabeled short trajectories sampled from it, FisherQuant runs two offline decisions to produce a quantized model and an optional BF16 exception list (Figure~\ref{fig:method}): Decision~1 determines the low-bit representation before packing (Section~\ref{sec:dec1}, Steps~1--2), while Decision~2 runs only under W4A4 after weight fitting to select projections to retain in BF16 (Section~\ref{sec:dec2}, Step~3). The same extracted eigenvectors can be reused across all low-bit formats (implementation details and spectral weights in Appendix~\ref{app:impl}).

A key projection matrix $W$ in grouped-query attention (GQA) illustrates the pipeline: multiplying column $j$ of $W$ by $s_j$ while dividing input activation channel $j$ by $s_j$ leaves the full-precision matrix multiply unchanged, yet lifts small critical weights above the 4-bit rounding floor. After channel rescaling, each hardware block in $W$ independently chooses the shared scale that best preserves critical weights. Under W4A4, we then measure how the output residual of $W$ impacts trajectories to decide whether it merits BF16 retention.

\subsection{Decision 1: Choosing the Low-Bit Representation}
\label{sec:dec1}

\textbf{Step 1: Covariant channel smoothing (W4A4 only).} SmoothQuant~\citep{xiao2023smoothquant} balances channels solely by activation and weight magnitudes, leaving small-magnitude yet sensitive channels buried beneath 4-bit rounding noise. Scaling column $j$ of $W$ by $s_j>0$ and input channel $j$ by $s_j^{-1}$ ($\widetilde W=WS$, $\widetilde X=XS^{-1}$, $S=\mathrm{diag}(s)$) preserves full-precision outputs while lifting sensitive channels ($s_j>1$) onto finer discrete levels inside the shared block. By the chain rule $\nabla_{\widetilde W}\ell=(\nabla_W\ell)S^{-1}$, the diagonal importance scales covariantly as $\widetilde I_{ij}=I_{ij}/s_j^2$ (Appendix~\ref{app:covariant}). Although amplification leaves the continuous quadratic cost $(I/s^2)(sd)^2=Id^2$ unchanged, its real benefit lies in shifting critical weights onto nonzero discrete grid points before rounding.

Let $a_j$ be the calibrated peak activation, $w_j$ the effective weight magnitude (blending peak magnitude with curvature-weighted RMS; Appendix~\ref{app:impl}), $f_j=(\sum_i I_{ij})^{1/2}$ the channel curvature norm, and $G_B$ the geometric mean of $f_j$ across a shared input-channel block (32 channels for MXFP4, 64 for HiFloat4). We set:
\begin{equation}
  s_j^{(0)} = \sqrt{\frac{a_j}{w_j}}\;\mathrm{clip}\!\left(\left(\frac{f_j}{G_B}\right)^{1/4},\;\frac{1}{4},\;4\right).
  \label{eq:smooth}
\end{equation}
Step~1 is applied jointly across projection groups sharing the same RMSNorm input (QKV and Gate/Up). The inverse scales $S^{-1}$ are folded offline into BF16 RMSNorm weights for zero runtime overhead, updating $\widetilde I_{ij}$ by the exact BF16 rounding ratio. Weight-only quantization skips Step~1 ($s\equiv\mathbf{1}$).

\textbf{Step 2: Parallel shared block-scale search (all formats).} Hardware shares a single scale $c\in\mathcal{C}_B$ across dozens of weights: widening $c$ avoids clipping isolated outliers but rounds many critical small weights to zero; conversely, when small weights strongly affect relative solution probabilities, modest outlier clipping preserves decision-critical precision. Adding mild damping $0.05\bar I$ to prevent zero-curvature weights from drifting, each block independently solves for its legal scale metadata in parallel, with no sequential Cholesky inversion as in GPTQ~\citep{frantar2023gptq} or MR-GPTQ~\citep{egiazarian2026mrgptq}:
\begin{equation}
  c_B^\star = \arg\min_{c\in\mathcal{C}_B}\sum_{i\in B}\left(\widetilde I_i + 0.05\bar I\right)\left[R_c(\widetilde w_i) - \widetilde w_i\right]^2,
  \label{eq:scale-search}
\end{equation}
where $R_c$ rounds to the discrete grid defined by scale $c$. One parallel operator (Eq.~\eqref{eq:scale-search}) directly supports three hardware formats (specifications in Appendix~\ref{app:impl}):
\begin{itemize}
  \item \textbf{3-bit asymmetric weight-only (group-32):} evaluates 64 candidates for INT3-Int (3-bit integer zero-point, 3.59~bpw) and 24 candidates for INT3-FP16 (FP16 bias, 4.00~bpw; vs.\ 3.50~bpw symmetric), packing over 30,000 expert matrices of Qwen3.5-35B-A3B in under 11 minutes on one card.
  \item \textbf{Single-level OCP MXFP4 (4.25~bpw, block-32):} searches \textbf{5 adjacent E8M0 shared exponents} around the default exponent per block. Because activation block exponents are computed dynamically at runtime, the exact same packed weights run unchanged under floor, Apple MLX ceil, and AMD midmax scaling rules~\citep{frumkin2026midmax}.
  \item \textbf{Three-level Ascend 960 HiFloat4 (4.50~bpw, block-64)~\citep{luo2026hifloat4}:} equips each 64-weight block with three-level nested scaling metadata. Standard rounding after Step~1 yields \textbf{FQ-Smooth} in 92~s; exact two-level dynamic programming over 7 adjacent legal base codes yields full \textbf{FQ} in 140~s.
\end{itemize}

\subsection{Decision 2 (Step 3): Selective BF16 Allocation (FQ-H)}
\label{sec:dec2}

When both weights and activations drop to 4 bits, a natural mixed-precision heuristic retains the layers with largest output-error norm in BF16. Large output norm, however, does not necessarily steer reasoning: some layers shift all candidate solutions uniformly, whereas a few sensitive layers rewrite choices at reasoning forks.

To quantify how quantizing layer $l$ alone reshapes relative solution probabilities, we apply the same logic from Section~\ref{sec:prelim} to output perturbations rather than weight perturbations. Let $\Delta Y_l$ be the output shift of layer $l$ when both weights and input activations are quantized to 4 bits. For each sampled trajectory, contracting the output log-probability gradient with $\Delta Y_l$ gives the first-order log-probability shift $z_{qm,l}$ (Figure~\ref{fig:method}(c)):
\begin{equation}
  z_{qm,l} = \left\langle \nabla_{Y_l}\log p_\theta(y_{qm}\mid x_q),\;\Delta Y_l\right\rangle,\qquad \Delta Y_l = Q_A(\widetilde X_l)Q_W(\widetilde W_l)^\top - \widetilde X_l\widetilde W_l^\top.
  \label{eq:zqml}
\end{equation}
As in Equation~\eqref{eq:pairwise}, taking the within-problem variance of $z_{qm,l}$ cancels global shifts shared across candidate solutions. Appendix~\ref{app:theory-kl} shows that $E_l$ estimates the exact local trajectory Fisher curvature along $\Delta Y_l$, preserving cross-coordinate interactions inside projection $l$. Given a BF16 budget fraction $p$ of total linear parameters $P_{\mathrm{lin}}$, whole-projection selection solves:
\begin{equation}
  E_l = \frac{1}{N}\sum_{q,m}(z_{qm,l}-\bar z_{q,l})^2,\qquad \max_{\mathcal{S}}\sum_{l\in\mathcal{S}} E_l \quad\text{subject to}\quad \sum_{l\in\mathcal{S}} |W_l| \le p P_{\mathrm{lin}}.
  \label{eq:knapsack}
\end{equation}
Because no parameter gradients are computed, a single backward pass per trajectory scores every projection simultaneously (${\sim}1$ minute). Greedy ranking by curvature density $\rho_l = E_l/|W_l|$ maps directly to native inference-engine \texttt{ignore\_layers}, while all remaining projections execute on native FP4 kernels.

\section{Does the Search Objective Matter?}
\label{sec:exp-w3}

Weight-only 3-bit quantization removes activation noise and isolates Decision~1: does scoring identical candidate grids by trajectory Fisher rescue reasoning and scale cleanly to a 35B MoE?

\subsection{Experimental Setup}
\label{sec:setup}

\textbf{Models and benchmarks.} We evaluate four reasoning models across three families: Qwen3-8B~\citep{yang2025qwen3}, DeepSeek-R1-Distill-Llama-8B~\citep{deepseek2025r1,grattafiori2024llama3}, Qwen3.5-35B-A3B~\citep{qwen2026qwen35} (hybrid MoE with 30 Gated DeltaNet linear-attention blocks, 10 full-attention blocks, shared experts, and 256 routed experts per layer~\citep{yang2025gateddeltanet}), and the small-capacity control Qwen3-0.6B (Appendix~\ref{app:robustness}). Main evaluation covers all 60 \textbf{AIME 2024 + 2025} problems at the native 32,768 context window (8 rollouts/problem for Qwen3-8B, 4 for Llama-8B and 35B-A3B; temperature 0.6, top-$p$ 0.95, top-$k$ 20). Cross-domain 16K benchmarks cover \textbf{MATH-500} ($500\times 2$)~\citep{hendrycks2021math,lightman2024verify}, \textbf{GPQA-Diamond} ($198\times 4$)~\citep{rein2024gpqa}, \textbf{LiveCodeBench} ($200\times 2$)~\citep{jain2025livecodebench}, and \textbf{MMLU-512} ($512\times 2$)~\citep{hendrycks2021mmlu}.

\textbf{Metrics and calibration.} We report single-sample accuracy Pass@1~($\uparrow$), majority-vote accuracy Vote@$k$~($\uparrow$), mean response length, truncation rate (fraction hitting the 32K cap,~$\downarrow$), and closure rate (fraction emitting \thinkclose{},~$\uparrow$). Prefix KL~($\downarrow$) measures token-wise teacher-forced forward KL against BF16 across 80 AIME response prefixes (up to 4,096 tokens each, ${\sim}$314K positions). Effective bit-width (bpw) includes linear weights, scale/bias metadata, and BF16 exceptions. Paired 95\% CIs and two-sided permutation $p$-values follow Appendix~\ref{app:impl}. For unlabeled offline calibration, the sole requirement is loop-free, multi-path short rollouts from the base policy: 8B models sample 4 short responses on each of 135 disjoint elementary math problems (MATH Level~1--2, avoiding hard-problem loops~\citep{lin2026stratedit}; 3.9~min on 8 cards), while Qwen3.5-35B-A3B samples short no-think traces on held-out MATH prompts (11.8~min on 8 cards).

\textbf{Formats and hardware.} Dynamic OCP MXFP4 activation blocks support floor, MLX-native ceil, and AMD midmax~\citep{frumkin2026midmax} E8M0 scaling rules (formulas in Appendix~\ref{app:impl}). Because E2M1 peaks at 6.0, conservative floor scaling wastes up to one bit of dynamic range below the block peak $a$; ceil and midmax map $a$ closer to 6.0, trading slight peak clipping for higher resolution on smaller activations. Unless noted otherwise, W4A4 baselines run under fixed floor. All W4A4 baselines share the same Qwen3-8B elementary math calibration set (RHT-32, QuaRot, SmoothQuant, FlatQuant, and MR-GPTQ; Appendix~\ref{app:impl}). Native FP4 throughput is measured on Apple M5 Pro (MLX 0.32.5, \texttt{mx.qqmm}). HiFloat4 is evaluated via fake quantization~\citep{luo2026hifloat4}.

\subsection{Equal-Grid 3-Bit Quantization}
\label{sec:equal-grid}

Table~\ref{tab:w3-equal} compares unweighted MSE against trajectory Fisher search on the exact same \texttt{4.00 bpw} affine INT3 grid with zero BF16 exceptions, alongside the compact \texttt{3.59 bpw} integer-zero-point format (INT3-Int). Unweighted MSE widens group scales to accommodate isolated outlier weights, rounding decision-critical small weights to zero and causing responses to stall without closing before hitting the 32K cap (44.2\% truncation on Qwen3-8B, 34.6\% on 35B-A3B).

\begin{table}[t]
\centering
\caption{\textbf{Zero-BF16 weight-only 3-bit quantization on identical affine INT3 grids (native 32K AIME).} Bit-widths include group-32 scale and zero-point/bias metadata (3.50/3.59/4.00~bpw). Paired 95\% CIs: 8B FQ vs.\ MSE $+28.12$~pp $[20.00, 36.46]$ ($p<10^{-4}$); 35B FQ vs.\ MSE $+15.00$~pp $[6.67, 23.75]$ ($p=0.0016$).}
\label{tab:w3-equal}
\small
\setlength{\tabcolsep}{5pt}
\resizebox{\textwidth}{!}{%
\begin{tabular}{lllrrrrr}
\toprule
Model & Grid \& Objective & Calibration & bpw (Size) & Pass@1 $\uparrow$ & Vote@$k$ $\uparrow$ & Mean Len & Trunc.\ (\%) $\downarrow$ \\
\midrule
Qwen3-8B & BF16 Base & Full precision & 16.00 (16.4 GB) & 71.25 & 80.0 & 16,450 & 11.3 \\
Qwen3-8B & Affine INT3, unweighted MSE & None & 4.00 (5.96 GB) & 34.17 & 45.0 & 21,912 & 44.2 \\
Qwen3-8B & \textbf{Affine INT3, traj.\ Fisher (FQ, $K=3$)} & \textbf{MATH (no AIME)} & \textbf{4.00 (5.96 GB)} & \textbf{62.29} & \textbf{75.0} & \textbf{17,937} & \textbf{12.9} \\
\midrule
Qwen3.5-35B-A3B & BF16 Base & Full precision & 16.00 (71.9 GB) & 84.17 & 88.3 & 18,553 & 14.6 \\
Qwen3.5-35B-A3B & Symmetric INT3 & None & 3.50 (19.4 GB) & 21.67 & 31.7 & 29,172 & 76.7 \\
Qwen3.5-35B-A3B & FQ, integer zero-point (INT3-Int) & Short no-think & 3.59 (19.8 GB) & 66.67 & 85.0 & 21,656 & 30.4 \\
Qwen3.5-35B-A3B & Affine INT3, unweighted MSE & None & 4.00 (21.5 GB) & 65.42 & 80.0 & 24,514 & 34.6 \\
Qwen3.5-35B-A3B & \textbf{Affine INT3, traj.\ Fisher (FQ, $K=3$)} & \textbf{Short no-think} & \textbf{4.00 (21.5 GB)} & \textbf{80.42} & \textbf{85.0} & \textbf{19,923} & \textbf{17.1} \\
\bottomrule
\end{tabular}%
}
\end{table}

Holding the grid and memory footprint fixed, replacing only the search objective boosts AIME Pass@1 by 28.1~pp on Qwen3-8B and 15.0~pp on Qwen3.5-35B-A3B, roughly halving truncation on both (Table~\ref{tab:w3-equal}). On the 35B MoE, zero-BF16 FQ lands within 3.8~pp of BF16 and removes nearly all post-answer rambling (extra tokens after first hitting the reference answer drop from $+48.9\%$ to $+0.9\%$; Appendix Table~\ref{tab:post-ans}). The two integer formats form a clean size--accuracy trade-off: INT3-Int beats unweighted MSE at a smaller footprint, and switching to an FP16 bias (INT3-FP16) closes most of the remaining gap to BF16. When calibrated on target-domain AIME traces (Appendix Table~\ref{tab:w3-ablation}), prompt-centered weighting likewise outperforms uncentered gradients.

\subsection{Where Precision Actually Matters in MoEs}
\label{sec:moe-loc}

Tables~\ref{tab:moe-curv} and~\ref{tab:moe-causal} decompose the symmetric 3-bit error of Qwen3.5-35B-A3B (Figure~\ref{fig:teaser}(a)) and test causality via BF16 restoration. The 256 routed experts per layer dominate parameter count and unweighted squared error, yet carry under a tenth of the rank-3 trajectory curvature (Eq.~\ref{eq:diag-proxy}). In contrast, the \textbf{resident dense core} (Gated DeltaNet, full-attention, and shared-expert layers) accounts for roughly 4\% of parameters yet absorbs over 90\% of trajectory-weighted error. Because the dense core executes on every token while each routed expert fires sparsely, its per-parameter sensitivity is two orders of magnitude higher (Table~\ref{tab:moe-curv}).

\begin{table}[t]
\centering
\caption{\textbf{Rank-3 trajectory curvature decomposition of Qwen3.5-35B-A3B (34.7B LM parameters) under group-32 symmetric 3-bit quantization.} \emph{Rel.\ Density} normalizes by quantized linear parameter share (97.0\% of LM parameters).}
\label{tab:moe-curv}
\small
\setlength{\tabcolsep}{6pt}
\resizebox{\textwidth}{!}{%
\begin{tabular}{lrrrr}
\toprule
Architecture Group & LM Param Share & Unweighted Err.\ Share & Rank-3 Curv.\ Share & Rel.\ Curv.\ Density (vs.\ Quant Mean) \\
\midrule
Gated DeltaNet projections (30L) & 2.92\% & 8.44\% & \textbf{47.75\%} & 15.89$\times$ \\
Full-attention projections (10L) & 0.79\% & 1.90\% & \textbf{32.29\%} & \textbf{39.82$\times$} {\footnotesize (vs.\ routed 414$\times$)} \\
Shared expert & 0.36\% & 0.41\% & \textbf{10.75\%} & 28.73$\times$ \\
\midrule
\textbf{Resident dense core subtotal} & \textbf{4.07\%} & \textbf{10.75\%} & \textbf{90.79\%} & \textbf{21.66$\times$} {\footnotesize (vs.\ routed 225$\times$)} \\
\textbf{Routed MoE experts (256/layer)} & \textbf{92.94\%} & \textbf{89.25\%} & \textbf{9.21\%} & \textbf{0.096$\times$} \\
\bottomrule
\end{tabular}%
}
\end{table}

\begin{table}[t]
\centering
\caption{\textbf{Causal ${\sim}$4\% BF16 restoration from the same collapsed INT3-Sym checkpoint (21.67\% Pass@1, 76.7\% truncation; native 32K AIME, $60\times 4$).} S-U (solved-uncommitted) is the fraction that derives the reference answer but fails to commit it. Dense core vs.\ routed weights: $+56.25$~pp $[45.83, 66.25]$ ($p<10^{-4}$).}
\label{tab:moe-causal}
\small
\setlength{\tabcolsep}{6pt}
\resizebox{\textwidth}{!}{%
\begin{tabular}{lrrrrr}
\toprule
Causal Branch & bpw & AIME Pass@1 (Vote@4) $\uparrow$ & Mean Len & Trunc.\ $\downarrow$ / Close $\uparrow$ & S-U (\%) $\downarrow$ \\
\midrule
Control: restore top 3.87\% routed ($I_i d_i^2$, element-wise) & 4.01 & 25.83\% (36.7\%) & 28,682 & 75.0\% / 25.8\% & 41.5\% \\
\textbf{Test: restore 4.07\% dense core (whole projection)} & \textbf{4.03} & \textbf{82.08\% (88.3\%)} & \textbf{19,943} & \textbf{15.0\% / 86.3\%} & \textbf{7.5\%} \\
\bottomrule
\end{tabular}%
}
\end{table}

Starting from the same collapsed INT3-Sym checkpoint, element-wise trajectory selection inside routed experts barely moves accuracy or truncation (Table~\ref{tab:moe-causal}). Restoring the resident dense core at whole-projection granularity recovers 56.25~pp over the routed control, lifting majority vote and closure rates together. Because the failure stems from scale distortion inside these resident modules, aligning block scales to trajectory curvature before packing recovers nearly the same accuracy with zero BF16 exceptions (Table~\ref{tab:w3-equal}).

\section{When Does Mixed Precision Actually Help?}
\label{sec:exp-w4a4}

Section~\ref{sec:exp-w3} removed activation error to isolate grid alignment. Under W4A4, dynamic activation quantization injects a second source of error at every projection output. We now ask how much accuracy a small BF16 budget buys after weight fitting, and why that payoff diverges sharply between single-level OCP MXFP4 and three-level HiFloat4.

\subsection{MXFP4 vs.\ HiFloat4 Near 4.5 bpw}
\label{sec:format-contrast}

\begin{figure}[t]
  \centering
  \includegraphics[width=\textwidth]{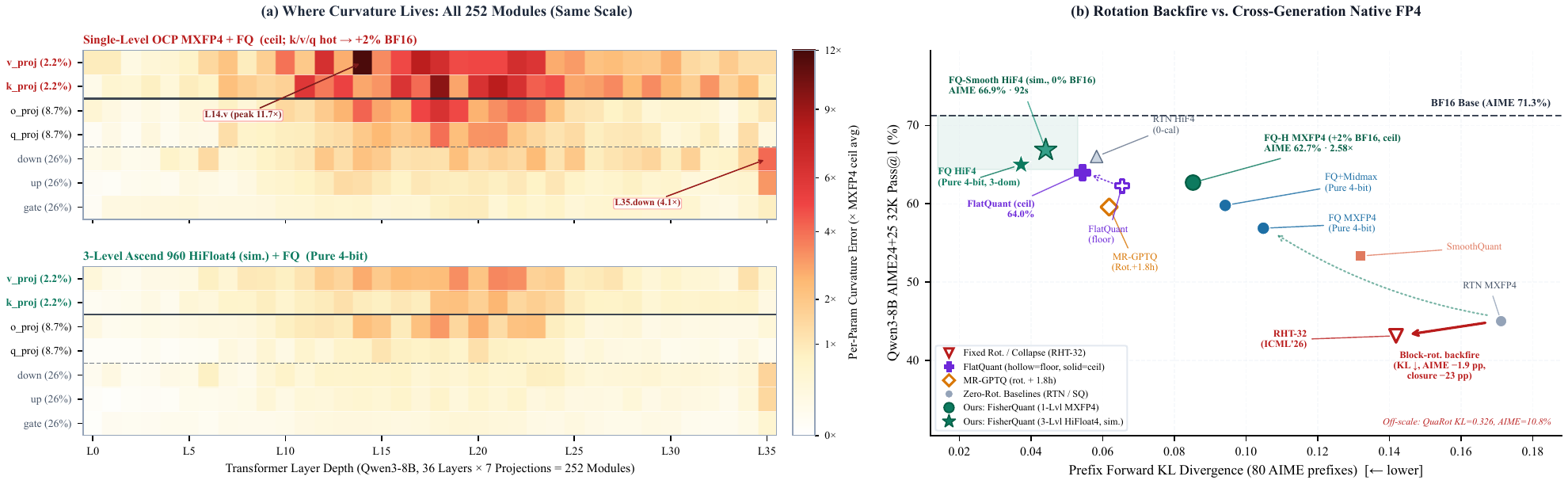}
  \caption{\textbf{Network-wide residual curvature and rotation overhead (Qwen3-8B).} (a) Joint output-residual curvature per parameter across all 252 linear modules on a shared scale (MXFP4 ceil mean $=1.0\times$). Three-level HiFloat4 cuts total curvature by 58\% and lowers the peak from $11.7\times$ (\texttt{L14.v\_proj}) to $3.4\times$. (b) Prefix KL versus native 32K AIME accuracy: block rotation RHT-32 lowers KL yet hurts free generation, rotation-free FQ-H (+2\% BF16, ceil) matches FlatQuant (ceil) with zero online overhead, and pure 4-bit HiFloat4 reaches 66.9\%.}
  \label{fig:overview}
\end{figure}

\begin{figure}[t]
  \centering
  \includegraphics[width=\textwidth]{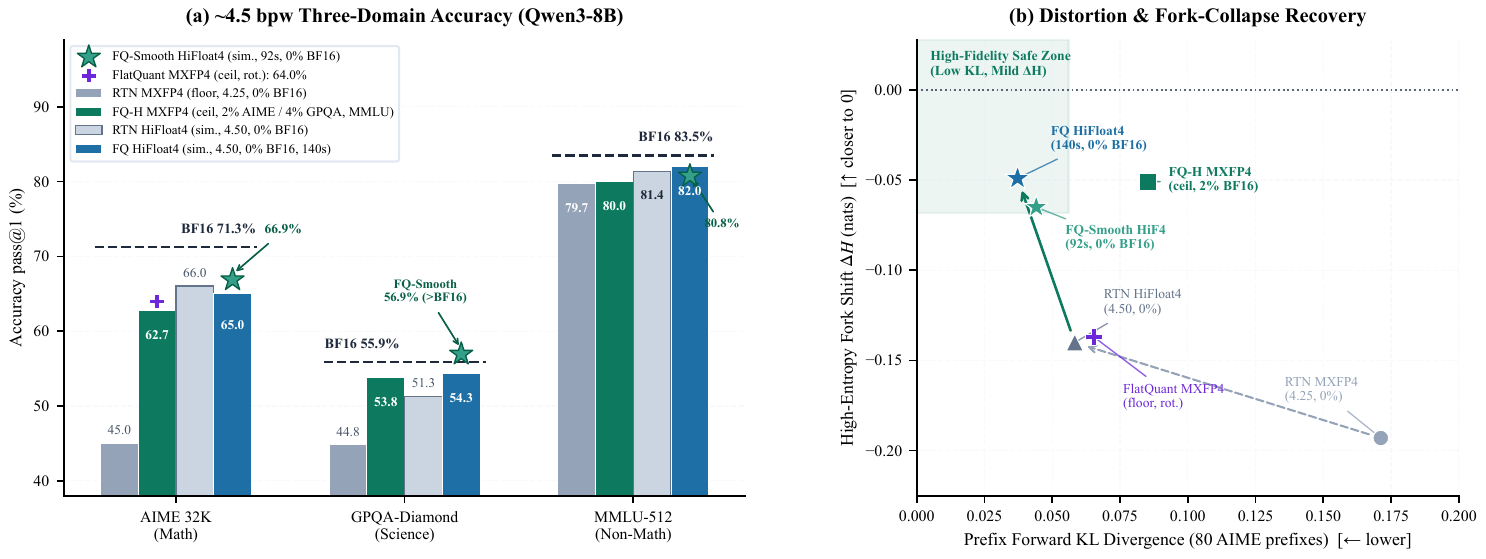}
  \caption{\textbf{Cross-format comparison near 4.5~bpw (Qwen3-8B).} (a) Three-domain accuracy: pure 4-bit HiFloat4 (FQ and 92~s FQ-Smooth) matches or exceeds single-level MXFP4 and FlatQuant (ceil). (b) Prefix KL versus high-entropy fork shift $\Delta H$ (FlatQuant shown under floor).}
  \label{fig:hif4}
\end{figure}

Near 4.5~bpw on Qwen3-8B, roughly 0.25 extra bpw can be spent two ways: subsidizing 4.25-bpw single-level MXFP4 with 2\% BF16 weights (4.48~bpw), or upgrading to three-level hardware microscaling (4.50~bpw HiFloat4, 0\% BF16). Figure~\ref{fig:overview} contrasts residual maps and free-generation accuracy, Table~\ref{tab:budget-sweep} sweeps the BF16 budget, Table~\ref{tab:three-dom} and Figure~\ref{fig:hif4} check three-domain fidelity, and Appendix Table~\ref{tab:ranking-ablation} compares projection-ranking criteria at a fixed 4\% budget.

\begin{table}[t]
\centering
\caption{\textbf{Cross-format BF16 budget sweep on Qwen3-8B (native 32K AIME).} MXFP4 uses MLX-native ceil; the last five rows use Ascend 960 HiFloat4.}
\label{tab:budget-sweep}
\footnotesize
\setlength{\tabcolsep}{4.5pt}
\begin{tabular}{lrrrrr}
\toprule
Configuration & BF16 & bpw & Prefix KL $\downarrow$ & AIME Pass@1 (Vote@8) $\uparrow$ & Mean Len (Trunc.\ \%) \\
\midrule
BF16 Base & 100\% & 16.00 & 0.0000 & 71.25 (80.0) & 16,450 (11.3) \\
MXFP4 FQ (ceil) & 0\% & 4.25 & 0.0958 & 56.25 (66.7) & 17,244 (6.9) \\
\textbf{MXFP4 FQ-H} {\footnotesize (rec., ceil)} & \textbf{2\%} & \textbf{4.48} & 0.0852 & \textbf{62.71} (71.7) & \textbf{16,737 (6.0)} \\
MXFP4 FQ-H (ceil) & 4\% & 4.72 & 0.0745 & 62.50 (75.0) & 17,023 (9.2) \\
MXFP4 FQ-H (ceil) & 6\% & 4.95 & 0.0699 & 62.92 (76.7) & 17,273 (9.8) \\
\midrule
HiFloat4 RTN & 0\% & 4.50 & 0.0583 & 66.04 (78.3) & 17,724 (12.5) \\
\textbf{HiFloat4 FQ-Smooth} & \textbf{0\%} & \textbf{4.50} & 0.0441 & \textbf{66.88} (75.0) & \textbf{16,066 (6.7)} \\
\textbf{HiFloat4 FQ} & \textbf{0\%} & \textbf{4.50} & \textbf{0.0372} & 65.00 (\textbf{78.3}) & 16,517 (9.6) \\
HiFloat4 FQ-H & 2\% & 4.73 & 0.0328 & 64.79 (75.0) & 16,612 (11.0) \\
HiFloat4 FQ-H & 4\% & 4.96 & 0.0296 & 62.29 (76.7) & 17,247 (11.5) \\
\bottomrule
\end{tabular}
\vspace{2pt}
{\footnotesize\emph{Paired 95\% CIs (AIME Pass@1):} MXFP4 2\% vs.\ 0\% $+6.46$~pp $[1.88, 11.26]$ ($p=0.0121$); HiFloat4 2\% vs.\ 0\% $-0.21$~pp $[-3.33, 2.92]$; cross-format contrast $+6.67$~pp $[0.63, 12.92]$.}
\end{table}

\begin{table}[t]
\centering
\caption{\textbf{Cross-format three-domain fidelity on Qwen3-8B (32K AIME + 16K GPQA-Diamond and MMLU-512).} High-entropy $\Delta H$ is mean entropy shift at fork steps ($H\ge 2.0$ nats; closer to 0 is better). 8-g Rep.\ denotes the fraction of responses containing any repeated 8-gram (reflecting question/option echo even at BF16).}
\label{tab:three-dom}
\small
\setlength{\tabcolsep}{6pt}
\resizebox{\textwidth}{!}{%
\begin{tabular}{lrrrrr}
\toprule
Configuration & BF16 / bpw & High-Ent.\ $\Delta H$ & AIME Pass@1 $\uparrow$ & GPQA (Trunc.\ \%) $\uparrow$ & MMLU (8-g Rep.\ \%) $\uparrow$ \\
\midrule
BF16 Base & 100\% / 16.00 & 0.000 & 71.25 & 55.9 (6.8) & 83.5 (45.3) \\
MXFP4 RTN (floor) & 0\% / 4.25 & $-0.193$ & 45.00 & 44.8 (12.6) & 79.7 (56.8) \\
MXFP4 FQ-H (2\%, ceil, rec.) & 2\% / 4.48 & ---$^\dagger$ & 62.71 & 50.5 (4.8) & 79.3 (49.7) \\
MXFP4 FQ-H (4\%, ceil) & 4\% / 4.72 & $-0.032$ & 62.50 & 53.8 (5.9) & 80.0 (47.2) \\
\midrule
HiFloat4 RTN & 0\% / 4.50 & $-0.140$ & 66.04 & 51.3 (11.5) & 81.4 (52.5) \\
\textbf{HiFloat4 FQ-Smooth} & \textbf{0\% / 4.50} & $-0.065$ & \textbf{66.88} & \textbf{56.9 (4.0)} & 80.8 (48.2) \\
\textbf{HiFloat4 FQ} & \textbf{0\% / 4.50} & \textbf{$-0.049$} & 65.00 & 54.3 (6.7) & \textbf{82.0 (47.8)} \\
HiFloat4 FQ-H & 2\% / 4.73 & $-0.055$ & 64.79 & 54.3 (7.6) & 81.6 (47.6) \\
\bottomrule
\end{tabular}%
}
\vspace{2pt}
{\footnotesize\emph{Paired tests:} HiFloat4 RTN vs.\ BF16 adds $+1{,}274$ AIME tokens ($p=0.0014$) and drops GPQA by $-4.6$~pp ($p=0.0062$); FQ-Smooth vs.\ RTN lifts GPQA by $+5.7$~pp ($p=0.0012$, trunc.\ $-7.5$~pp, $p<10^{-4}$) and cuts MMLU repetition by $-4.3$~pp ($p=0.0031$); FQ vs.\ RTN cuts MMLU repetition by $-4.7$~pp ($p=0.0017$). $^\dagger$Measured under the FP32 32-trace reference as $-0.0396$ (Appendix Table~\ref{tab:dual-axis}).}
\end{table}

On single-level MXFP4, nearly all single-sample accuracy gain arrives in the first 2\% of BF16 weights. Under ceil scaling, retaining 2\% of linear weights lifts AIME Pass@1 by 6.5~pp ($p=0.0121$; Table~\ref{tab:budget-sweep}) and matches FlatQuant under both floor and matched ceil scaling ($-1.25$~pp, $p=0.674$) with zero online rotations and stock native kernels. Under floor as well, 2\% FQ-H captures the full Pass@1 gain of 4\%. Expanding ceil to 4\% or 6\% plateaus Pass@1 near 63\% while continuing to lift Vote@8, making 2\% the clear sweet spot. At a fixed 4\% budget (Appendix Table~\ref{tab:ranking-ablation}), joint output-residual ranking also outperforms diagonal weight-error ranking under both activation rules.

On three-level HiFloat4, extra BF16 weights deliver zero benefit. Allocating 2\% BF16 lowers Prefix KL slightly yet leaves AIME Pass@1 unchanged ($-0.2$~pp, $p=1.000$) and brings no gain on GPQA or MMLU; the same 2\% budget buys 6.7~pp more on MXFP4 than on HiFloat4 (Table~\ref{tab:budget-sweep}). Raising the budget to 4\% saturates outright (Pass@1 $65.0\%\to 62.3\%$, Vote@8 $78.3\%\to 76.7\%$). As Figure~\ref{fig:overview}(a) explains, three-level microscaling cuts total output-residual curvature by 58\% and compresses the hotspot peak from $11.7\times$ to $3.4\times$ (Appendix~\ref{app:impl}), eliminating the bottlenecks that otherwise require BF16 rescue.

Even on HiFloat4, pure 4-bit FQ remains essential for cross-domain fidelity. Uncalibrated HiFloat4 RTN masks substantial distortion if evaluated on AIME alone (Table~\ref{tab:three-dom}, Figure~\ref{fig:hif4}(b)): it contracts high-entropy forks, lengthens AIME outputs, lowers GPQA accuracy, and raises MMLU repetition. The 92~s FQ-Smooth variant leads on AIME and GPQA, while the 140~s full FQ (exact two-level DP) delivers the lowest Prefix KL, least fork contraction, and best MMLU score, both at zero BF16 cost.

\subsection{Baseline Comparison Under Fixed floor and Matched ceil Scaling}
\label{sec:baselines-floor}

\begin{figure}[t]
  \centering
  \includegraphics[width=\textwidth]{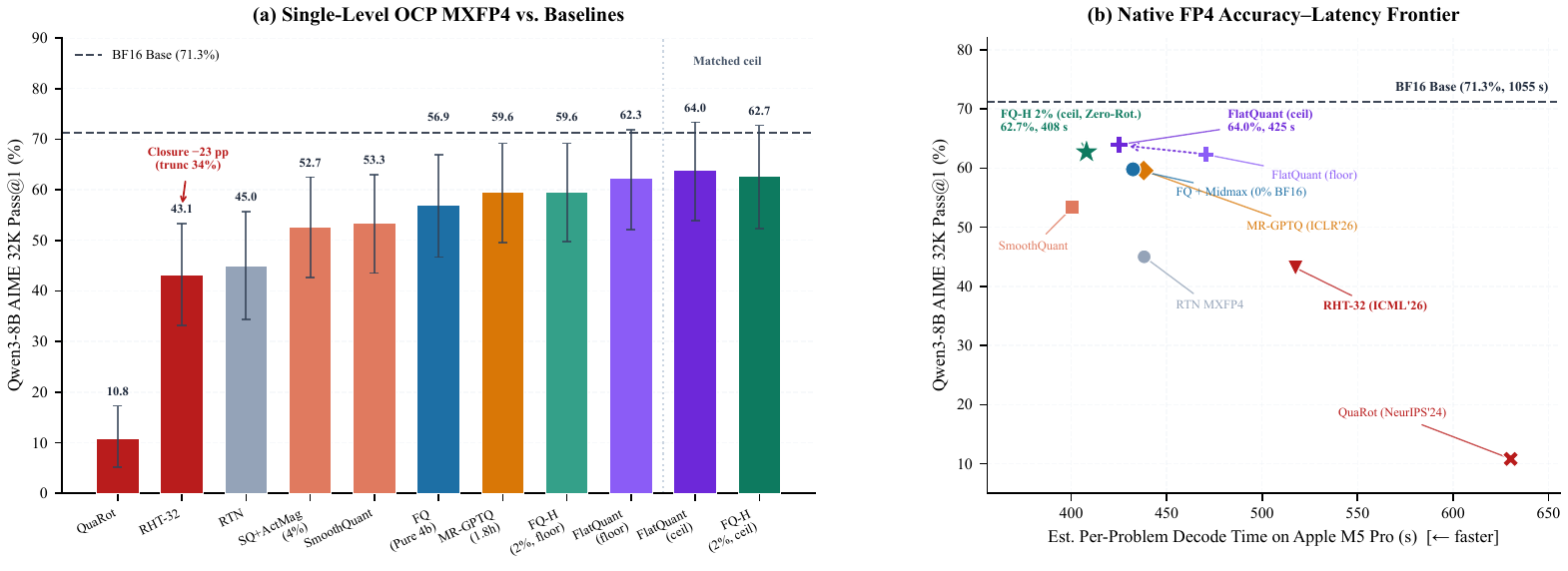}
  \caption{\textbf{Single-level OCP MXFP4 comparison and accuracy--latency frontier (Qwen3-8B).} (a) Native 32K AIME accuracy with 95\% bootstrap CIs across floor and matched ceil rules. (b) Estimated per-problem decode time (\texttt{mean length} $\times$ M5 Pro L=512 step latency) versus accuracy.}
  \label{fig:mxfp4-sota}
\end{figure}

Table~\ref{tab:sota-floor} and Figure~\ref{fig:mxfp4-sota} benchmark FisherQuant against online-rotation and Hessian-inversion baselines under both fixed OCP floor and matched MLX-native ceil activation scaling (plus zero-repack Midmax reuse). All baselines share the exact same 135 elementary math calibration prompts.

\begin{table}[t]
\centering
\caption{\textbf{Qwen3-8B single-level OCP MXFP4 comparison under floor, midmax, and matched ceil scaling (native 32K AIME).} Online decode overhead is measured relative to native W4A4 on Apple M5 Pro (Metal); mean response length is 17,997 tokens for FlatQuant (floor) and 16,257 for FlatQuant (ceil).}
\label{tab:sota-floor}
\small
\setlength{\tabcolsep}{5pt}
\resizebox{\textwidth}{!}{%
\begin{tabular}{lrlrrrr}
\toprule
Method & bpw & Online Decode Overhead & Prefix KL $\downarrow$ & Pass@1 $\uparrow$ & Vote@8 $\uparrow$ & Trunc.\ $\downarrow$ \\
\midrule
BF16 Base & 16.00 & Baseline (64.1 ms/tok) & 0.0000 & 71.25 & 80.0 & 11.3 \\
\midrule
\multicolumn{7}{l}{\emph{Pure 4-bit (0\% BF16, floor)}} \\
Round-to-nearest (RTN) & 4.25 & Native kernel (0 ms) & 0.1712 & 45.00 & 55.0 & 10.8 \\
QuaRot~\citep{ashkboos2024quarot} & 4.25 & Custom kernel (+0.94 ms) & 0.3258 & 10.83 & 18.3 & 63.8 \\
RHT-32~\citep{castro2025quartet,shao2026blockrotation} & 4.25 & Custom kernel (+0.76 ms) & 0.1419 & 43.12 & 58.3 & 34.0 \\
SmoothQuant (SQ)~\citep{xiao2023smoothquant} & 4.25 & Native kernel (0 ms) & 0.1366 & 53.33 & 63.3 & 6.5 \\
SQ + unweighted 5-exp search & 4.25 & Native kernel (0 ms) & 0.1225 & 57.29 & 68.3 & 8.3 \\
\textbf{FQ (ours, floor)} & \textbf{4.25} & \textbf{Native kernel (0 ms)} & 0.1048 & 56.88 & \textbf{71.7} & 9.6 \\
MR-GPTQ (+1.8h offline)~\citep{egiazarian2026mrgptq} & 4.25 & Custom kernel (+0.76 ms) & \textbf{0.0618} & 59.58 & 73.3 & 12.3 \\
FlatQuant~\citep{sun2025flatquant} & 4.25 & Custom kernel (+1.42 ms) & 0.0654 & 62.29 & 70.0 & 13.5 \\
\midrule
\multicolumn{7}{l}{\emph{Zero-repack activation-rule reuse (0\% BF16, midmax)}} \\
\textbf{FQ + Midmax}~\citep{frumkin2026midmax} & \textbf{4.25} & \textbf{Native kernel (0 ms)} & 0.0942 & \textbf{59.79} & 70.0 & \textbf{7.3} \\
\midrule
\multicolumn{7}{l}{\emph{Rotation-free mixed precision (2\%--4\% BF16, floor)}} \\
FQ-H (2\%, floor) & 4.47 & Native kernel & 0.0992 & 59.58 & 73.3 & 12.5 \\
SQ + activation mag.\ (ActMag) & 4.72 & Native kernel ($+0.91$~ms) & 0.1301 & 52.71 & 63.3 & 11.3 \\
\textbf{FQ-H (4\%, floor)} & \textbf{4.72} & \textbf{Native kernel ($+0.91$~ms)} & 0.0912 & \textbf{59.38} & \textbf{76.7} & 12.1 \\
\midrule
\multicolumn{7}{l}{\emph{Matched MLX-native ceil scaling}} \\
FlatQuant (ceil)~\citep{sun2025flatquant} & 4.25 & Custom kernel (+1.42 ms) & \textbf{0.0544} & \textbf{63.96} & \textbf{73.3} & 6.7 \\
\textbf{FQ-H (2\%, ceil, rec.)} & \textbf{4.48} & \textbf{Native kernel ($-0.34$~ms)} & 0.0852 & 62.71 & 71.7 & \textbf{6.0} \\
\bottomrule
\end{tabular}%
}
\end{table}

Table~\ref{tab:sota-floor} and Figure~\ref{fig:mxfp4-sota} cleanly separate three regimes. Fixed online rotations degrade free generation: QuaRot collapses outright, and while RHT-32 lowers Prefix KL relative to RTN, it triples truncation and cuts closure by 23.1~pp at 32K. Learned transforms (FlatQuant) and rotated-space Cholesky inversion (MR-GPTQ) compress average Prefix KL effectively, but require custom online kernels ($+1.42$~ms/tok decode overhead for FlatQuant) or 1.8~hours of offline solving.

Pure 4-bit FQ improves fidelity over SQ with unweighted 5-exp search on Prefix KL ($-14.4\%$), Vote@8 ($+3.4$~pp), and high-entropy fork preservation ($-0.012$ vs.\ $-0.120$ nats; Appendix Table~\ref{tab:dual-axis}), with single-sample Pass@1 differing by only 0.4~pp within sampling noise. Switching only the runtime activation rule to AMD midmax (leaving packed weights completely untouched) lifts FQ to 59.79\% on stock kernels, matching 1.8-hour MR-GPTQ.

Adding trajectory-guided BF16 protection captures its main gain at 2\% under both activation rules. Under floor, 4\% FQ-H outperforms activation-magnitude selection (ActMag) at identical 4.72~bpw by 6.7~pp in Pass@1 (59.38\% vs.\ 52.71\%) and 13.4~pp in Vote@8 (76.7\% vs.\ 63.3\%), while 2\% FQ-H matches 4\% FQ-H (59.58\% vs.\ 59.38\%). Switching to MLX-native ceil lifts both FlatQuant and FQ-H; rotation-free 2\% FQ-H matches FlatQuant in AIME accuracy (62.7\% vs.\ 64.0\%, $p=0.674$) with lower truncation (6.0\% vs.\ 6.7\%), native-kernel speedup ($-0.34$~ms/tok vs.\ uniform W4A4; Table~\ref{tab:m5pro}), and no online transforms, placing it squarely on the accuracy--latency Pareto frontier (Figure~\ref{fig:mxfp4-sota}(b)).

\section{Generalization, Reasoning Behavior, and Efficiency}
\label{sec:gen}

\subsection{Cross-Domain and Cross-Family Transfer}
\label{sec:transfer}

Curvature estimated from just 135 elementary math prompts transfers without target-domain tuning to math, science, coding, and general knowledge (Tables~\ref{tab:xdom-w4a4}--\ref{tab:xdom-w3}), and across model families to DeepSeek-R1-Distill-Llama-8B (Appendix Table~\ref{tab:llama}).

\begin{table}[t]
\centering
\caption{\textbf{Four-domain transfer on Qwen3-8B under W4A4 OCP MXFP4 (floor, 16K context).} Entries report Pass@1~(\%) with mean token length in parentheses.}
\label{tab:xdom-w4a4}
\small
\setlength{\tabcolsep}{5pt}
\resizebox{\textwidth}{!}{%
\begin{tabular}{lrrrrr}
\toprule
OCP MXFP4 Config & bpw / BF16 & MATH-500 ($500\times 2$) & GPQA ($198\times 4$) & LiveCodeBench ($200\times 2$) & MMLU ($512\times 2$) \\
\midrule
BF16 Base & 16.00 / 100\% & 89.5 (4,994) & 55.9 (8,598) & 54.3 (11,396) & 83.5 (2,008) \\
RTN (floor) & 4.25 / 0\% & 85.2 (5,418) & 44.8 (9,111) & 37.5 (12,885) & 79.7 (2,159) \\
SmoothQuant (floor) & 4.25 / 0\% & 87.2 (\textbf{4,830}) & 46.7 (8,296) & 47.8 (12,121) & 78.9 (1,931) \\
\textbf{FQ (floor)} & \textbf{4.25 / 0\%} & 88.6 (5,066) & 48.5 (8,404) & 46.0 (12,063) & 80.3 (2,028) \\
\textbf{FQ-H (4\%, floor)} & \textbf{4.72 / 4\%} & 87.6 (4,939) & 49.6 (8,263) & 47.5 (\textbf{11,647}) & \textbf{80.4} (\textbf{1,889}) \\
\textbf{FQ-H (2\%, ceil, rec.)} & \textbf{4.48 / 2\%} & \textbf{89.1} (4,904) & \textbf{50.5} (\textbf{7,874}) & \textbf{48.0} (11,896) & 79.3 (1,942) \\
\bottomrule
\end{tabular}%
}
\end{table}

\begin{table}[t]
\centering
\caption{\textbf{Three-domain weight-only 3-bit transfer on Qwen3-8B (16K context).} Entries report Pass@1~(\%) with mean length in parentheses.}
\label{tab:xdom-w3}
\footnotesize
\setlength{\tabcolsep}{4pt}
\begin{tabular}{lrrrr}
\toprule
W3A16 3-Bit Config & Format / Outlier & MATH-500 & GPQA & LiveCodeBench \\
 & & {\scriptsize ($500\times 2$)} & {\scriptsize ($198\times 4$)} & {\scriptsize ($200\times 2$)} \\
\midrule
BF16 Base & 16.00 bpw / 100\% & 89.5 (4,994) & 55.9 (8,598) & 54.3 (11,396) \\
INT3-Sym & 3.50 bpw / 0\% & 51.6 (12,342) & 20.8 (11,237) & 2.8 (16,112) \\
INT3 + 1\% outlier (SqueezeLLM-style) & 3.82 bpw / 1\% & 85.1 (5,977) & 48.2 (8,836) & 44.0 (12,695) \\
\textbf{FQ Affine INT3} & \textbf{4.00 bpw / 0\%} & \textbf{87.5} (5,228) & \textbf{51.0} (8,658) & \textbf{46.8} (12,011) \\
\bottomrule
\end{tabular}
\end{table}

Under Qwen3-8B W4A4 (floor), pure 4-bit FQ beats RTN on all four benchmarks; 4\% FQ-H achieves the best GPQA (49.6\%) and MMLU (80.4\%) scores with shorter outputs and matches SmoothQuant on LiveCodeBench (47.5\% vs.\ 47.8\%). The recommended 2\% ceil layout (4.48~bpw) leads on MATH-500 (89.1\%), LiveCodeBench (48.0\%), and floor/2\%-ceil GPQA (50.5\%, 4.8\% truncation), while 4\% ceil lifts GPQA to 53.8\% and lowers MMLU repetition to 47.2\% (Table~\ref{tab:three-dom}). On weight-only 3-bit transfer (Table~\ref{tab:xdom-w3}), FQ Affine INT3 with zero sparse outliers outperforms the 1\% outlier baseline by 2.4--2.8~pp across all three reasoning tasks.

\begin{figure}[t]
  \centering
  \includegraphics[width=\textwidth]{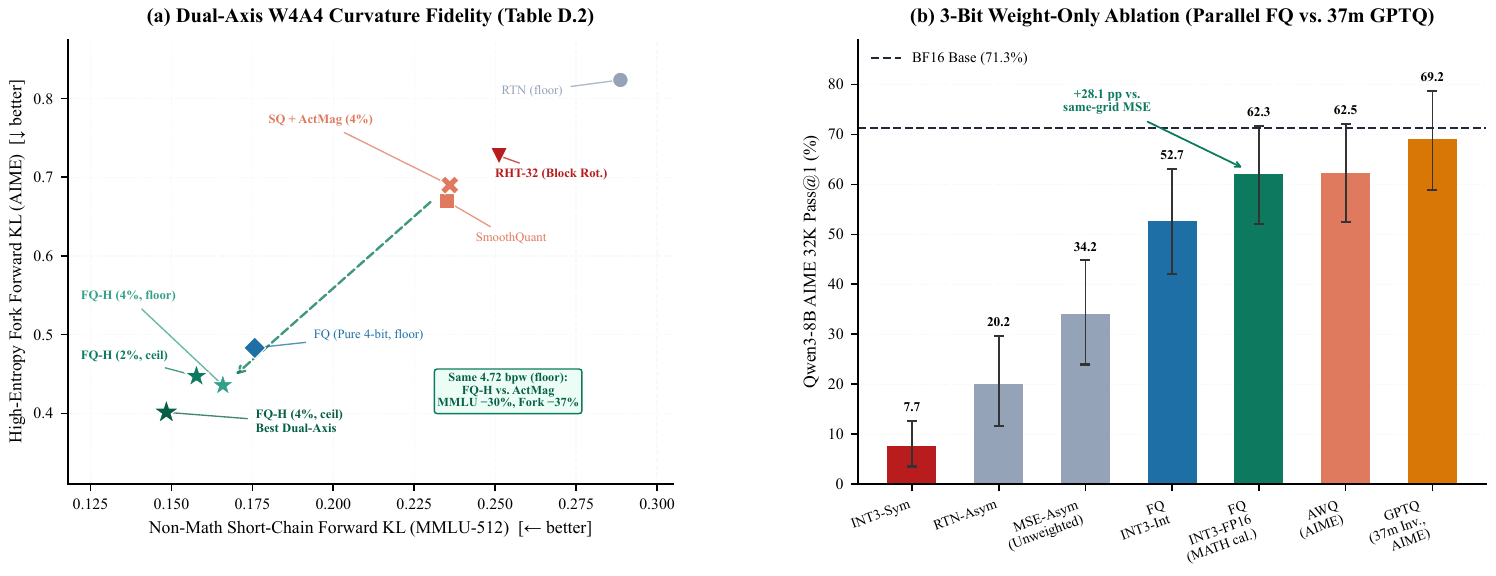}
  \caption{\textbf{Qwen3-8B dual-axis fidelity ablation and 3-bit baseline comparison.} (a) Non-math short-chain MMLU KL versus long-chain AIME high-entropy fork KL (Appendix Table~\ref{tab:dual-axis}): at identical \texttt{4.72 bpw} (floor), FQ-H cuts both axes by 30\% and 37\% over ActMag. (b) Weight-only 3-bit ablation contrasting zero-target-domain/uncalibrated methods (left) against AIME-calibrated baselines (AWQ, sequential GPTQ; right).}
  \label{fig:ablation}
\end{figure}

The framework transfers cleanly to \textbf{DeepSeek-R1-Distill-Llama-8B} (Appendix Table~\ref{tab:llama}): MXFP4 FQ-H lifts AIME by 13.8~pp over RTN and brings truncation back to the BF16 baseline, while Affine INT3 FQ beats INT3-Sym by 17.5~pp. Figure~\ref{fig:ablation} (Appendix Tables~\ref{tab:dual-axis} and~\ref{tab:w3-ablation}) isolates each component. In Figure~\ref{fig:ablation}(a), FQ-H cuts non-math short-chain KL by 30\% and AIME high-entropy fork KL by 37\% relative to equal-bpw ActMag. In Figure~\ref{fig:ablation}(b), zero-target-domain parallel FQ (4.00~bpw) matches AIME-calibrated AWQ (3.59~bpw). Sequential GPTQ reaches higher accuracy on dense 8B, but cannot directly handle dynamic activations (W4A4) or scale efficiently to 30,000+ MoE expert matrices.

\subsection{How Quantization Alters Reasoning Behavior}
\label{sec:behavior}

\begin{figure}[t]
  \centering
  \includegraphics[width=\textwidth]{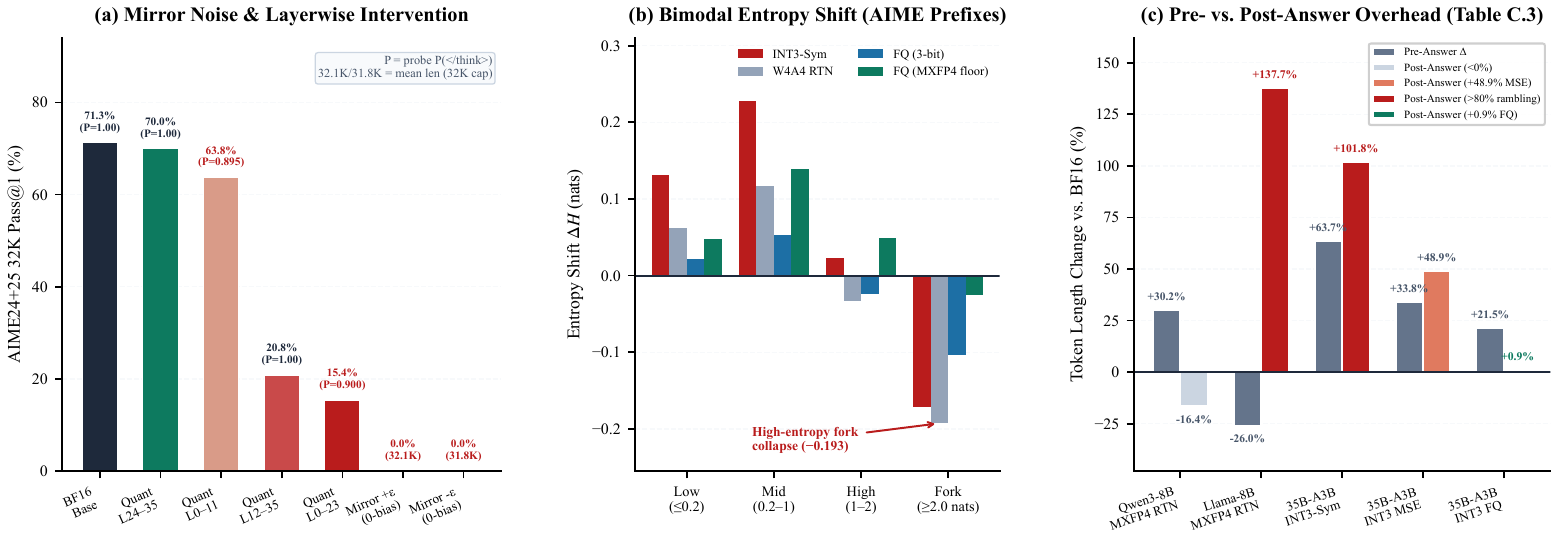}
  \caption{\textbf{Behavioral diagnostics and pre-/post-answer overhead.} (a) Mirror-noise control ($+\varepsilon$ and $-\varepsilon$ both hit 0\% at 32K) and layerwise INT3-Sym interventions (\texttt{P}: \thinkclose{} probability on 100 clean prefixes). (b) Four-bin entropy shift on AIME prefixes showing fork collapse ($-0.193$ nats) and recovery under FQ ($-0.025$ nats). (c) Pre- vs.\ post-answer length shifts (Table~\ref{tab:post-ans}): Llama-8B and 35B-A3B INT3-Sym more than double post-answer rambling, whereas FQ reduces it to $+0.9\%$.}
  \label{fig:mechanism}
\end{figure}

Three behavioral mechanisms explain how low-bit quantization disrupts reasoning (Figure~\ref{fig:mechanism}).

\paragraph{Recognizing vs.\ reaching a stopping point (Figure~\ref{fig:mechanism}(a), Appendix Table~\ref{tab:layerwise}).} To test whether quantized models still recognize when thinking should end, we feed 100 clean BF16 prefixes ending one step before \thinkclose{} and record the next-token probability of \thinkclose{}. Protecting shallow layers \texttt{L0--11} while quantizing \texttt{L12--35} preserves a probe probability of 1.000 (identical to quantizing only \texttt{L24--35}), yet collapses free-generation closure to 42.5\% (20.8\% AIME, versus 88.8\% closure and 70.0\% AIME for \texttt{L24--35}). Conversely, quantizing only \texttt{L0--11} dips the local probe to 0.895 while keeping free-generation closure steady at 90.4\% (63.8\% AIME). Clean prefixes bypass accumulated rollout drift, so static probes cannot substitute for full-length generation.

\paragraph{Opposite pre- and post-answer overhead across families (Figure~\ref{fig:mechanism}(c), Appendix Table~\ref{tab:post-ans}).} Measuring token changes before and after first hitting the reference answer on problems solved by both BF16 and quantized models reveals opposite failure modes: MXFP4 RTN lengthens Qwen3-8B before the answer ($+30.2\%$) and shortens it after ($-16.4\%$), whereas on Llama-8B it shortens pre-answer reasoning ($-26.0\%$) and more than doubles post-answer rambling ($+137.7\%$). On Qwen3.5-35B-A3B, INT3-Sym wastes over 8,000 extra tokens post-answer ($+101.8\%$), which pure 3-bit FQ compresses down to $+0.9\%$.

\paragraph{Mirror-noise collapse and bimodal entropy distortion (Figure~\ref{fig:mechanism}(a--b)).} Binned by token entropy (Figure~\ref{fig:mechanism}(b)), uncalibrated quantization hesitates where BF16 is certain ($\Delta H>0$) yet narrows exploration at high-entropy reasoning forks ($H\ge 2.0$ nats, $\Delta H=-0.193$ nats under MXFP4 RTN); pure 4-bit FQ removes nearly 90\% of this fork collapse ($-0.025$ nats). Injecting sign-flipped zero-mean Gaussian noise matched in magnitude to INT3-Sym error ($+\varepsilon$ and $-\varepsilon$) collapses both Qwen3-8B copies to 0.0\% at the 32K cap (Figure~\ref{fig:mechanism}(a)), confirming that second-order variance along sensitive coordinates (rather than rounding-bias sign) drives collapse. Across both dense and MoE architectures, trajectory curvature concentrates in attention and the resident dense core (Figures~\ref{fig:overview}(a) and~\ref{fig:teaser}(a)), explaining why short elementary math calibration transfers across domains.

\subsection{Inference Efficiency}
\label{sec:efficiency}

\begin{figure}[t]
  \centering
  \includegraphics[width=\textwidth]{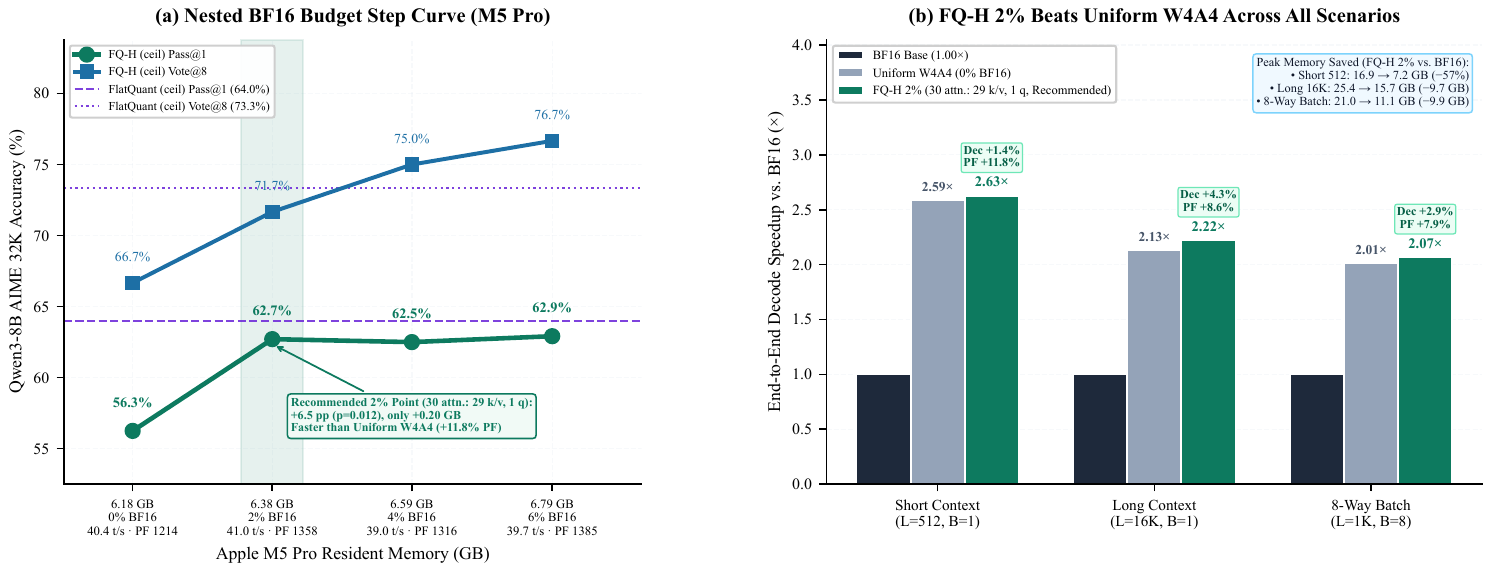}
  \caption{\textbf{End-to-end FP4 deployment on Apple M5 Pro (stock MLX kernels).} (a) Nested BF16 ladder (0/2/4/6\%, ceil) against matched FlatQuant (ceil) baselines (Pass@1 64.0\%, Vote@8 73.3\%): 2\% (+0.20~GB, 30 attention projections) peaks decode throughput at 41.0~tok/s. (b) Decode speedup over BF16 and prefill/decode gains over uniform W4A4.}
  \label{fig:deploy}
\end{figure}

We benchmark unmodified 36-layer Qwen3-8B on Apple M5 Pro (51.5~GB unified memory, MLX 0.32.5) using stock Metal \texttt{mx.qqmm} kernels (Table~\ref{tab:m5pro}, Figure~\ref{fig:deploy}). The 2\% FQ-H layout keeps 30 attention projections in BF16 (nearly all slim GQA \texttt{k/v\_proj} matrices; full list in Appendix~\ref{app:impl}), adding only 0.20~GB of resident memory over uniform W4A4. We quantize the model directly in MLX under this exact 2\% mask to measure end-to-end throughput.

\begin{table}[t]
\centering
\caption{\textbf{End-to-end throughput and peak unified memory of full 36-layer Qwen3-8B on Apple M5 Pro native MXFP4 (MLX 0.32.5, stock kernels).} Batch-8 reports aggregate throughput.}
\label{tab:m5pro}
\small
\setlength{\tabcolsep}{5pt}
\resizebox{\textwidth}{!}{%
\begin{tabular}{rrlrrrr}
\toprule
Batch & In / Out & Precision Layout & Prefill (tok/s) $\uparrow$ & Decode (tok/s) $\uparrow$ & Peak Mem (GB) $\downarrow$ & PF / Dec vs.\ Uniform \\
\midrule
1 & 512 / 128 & BF16 Base & 1,398 & 15.60 (1.00$\times$) & 16.85 & Reference \\
1 & 512 / 128 & Uniform W4A4 (0\%) & 1,214 & 40.44 (2.59$\times$) & 6.99 & Baseline \\
1 & 512 / 128 & \textbf{W4A4 + 2\% (FQ-H)} & \textbf{1,358} & \textbf{41.01 (2.63$\times$)} & \textbf{7.20} & \textbf{+11.8\% / +1.4\%} \\
\midrule
1 & 16,384 / 64 & BF16 Base & 1,085 & 13.14 (1.00$\times$) & 25.39 & Reference \\
1 & 16,384 / 64 & Uniform W4A4 (0\%) & 956 & 28.01 (2.13$\times$) & 15.45 & Baseline \\
1 & 16,384 / 64 & \textbf{W4A4 + 2\% (FQ-H)} & \textbf{1,039} & \textbf{29.22 (2.22$\times$)} & \textbf{15.66} & \textbf{+8.6\% / +4.3\%} \\
\midrule
8 & 1,024 / 128 & BF16 Base & 1,321 & 110.7 (1.00$\times$) & 20.97 & Reference \\
8 & 1,024 / 128 & Uniform W4A4 (0\%) & 1,239 & 222.7 (2.01$\times$) & 10.90 & Baseline \\
8 & 1,024 / 128 & \textbf{W4A4 + 2\% (FQ-H)} & \textbf{1,337} & \textbf{229.0 (2.07$\times$)} & \textbf{11.10} & \textbf{+7.9\% / +2.9\%} \\
\bottomrule
\end{tabular}%
}
\end{table}

Across all three workloads in Table~\ref{tab:m5pro}, the 2\% mixed layout outperforms uniform W4A4 in both accuracy and speed: prefill improves by 7.9\%--11.8\% and decode by 1.4\%--4.3\%, reaching 2.63$\times$ BF16 decode speed while cutting peak memory by nearly 10~GB at 16K context and 8-way batching. Generating 1,024 tokens from a 170-token AIME prompt drops latency from 61.69~s (BF16) to 23.95~s (2.58$\times$), slightly faster than uniform W4A4 (24.00~s). Figure~\ref{fig:deploy}(a) explains why 2\% balances accuracy and speed: the top 2\% selects 30 attention projections (29 slim GQA \texttt{k/v\_proj} matrices, each one-twelfth the size of an MLP matrix, plus one \texttt{q\_proj}), so skipping their online quantization and packing kernels saves more launch overhead than the extra BF16 weight reads cost. Expanding to 4\% or 6\% pulls wide MLP and \texttt{o\_proj} matrices into BF16, raising weight traffic and slowing decode below uniform W4A4 (39.0--39.7 vs.\ 40.4~tok/s).

\section{Related Work}
\label{sec:related}

\textbf{Importance weighting.} Post-training quantization commonly scores weight error via input-activation Hessians (GPTQ~\citep{frantar2023gptq}, building on second-order sensitivity pruning~\citep{hassibi1993obs}), channel activation and outlier statistics (\texttt{LLM.int8()}, SmoothQuant, AWQ~\citep{dettmers2022int8,lin2024awq,xiao2023smoothquant}), or uncentered gradients paired with sparse outlier storage (SqueezeLLM~\citep{kim2024squeezellm}). Building on prompt-centered sequence policy geometry~\citep{lin2026steepest}, FisherQuant applies trajectory Fisher variance directly to discrete shared-scale selection and joint output-residual scoring. Unlike targeted weight-editing methods that fine-tune BF16 weights to shorten chains (StratEdit~\citep{lin2026stratedit}), FisherQuant minimizes unbiased second-order trajectory divergence under low-bit hardware constraints.

\textbf{Activation transforms and rotation-free FP4.} Online rotations, Hadamard incoherence, and learned transforms (QuIP\#, QuaRot, SpinQuant, FlatQuant, Quartet, RHT-32, MR-GPTQ~\citep{ashkboos2024quarot,castro2025quartet,egiazarian2026mrgptq,liu2025spinquant,shao2026blockrotation,sun2025flatquant,tseng2024quipsharp}) flatten activation outliers using custom online kernels or sequential inversions, while rotation-free work explores microscaling scales, residual decompositions, and exponent rounding thresholds (FOCUS, QuantForge, Midmax~\citep{frumkin2026midmax,shang2026quantforge,yan2026focus}). Our experiments separate uncompensated fixed rotations (which harm long-chain closure) from compensated or learned transforms, and show that rotation-free trajectory alignment composes directly with Midmax and stock FP4 kernels.

\textbf{Quantized reasoning and HiFloat4.} Recent studies diagnose accuracy drops, repetition loops, and overthinking~\citep{chen2024overthinking} in quantized reasoning models~\citep{bao2026ratio,liu2025quantreasoning,lotfi2026quantized,weng2026lost}, proposing attention compensation (AYOT~\citep{wang2026ayot}) or self-generated trajectory fine-tuning (Right On Q~\citep{zheng2026rightonq}). In parallel, three-level HiFloat4 has been explored for format design, calibration, pre-training, and RL post-training~\citep{huang2026hifloat4,luo2026hifloat4,mak2026hifloat4,taghian2026hifloat4}. Local trajectory curvature accounts for both findings: single-level MXFP4 benefits from 2\% BF16 retention due to coarser scaling, whereas three-level HiFloat4 avoids mixed precision through finer nested scaling.

\section{Conclusion and Limitations}
\label{sec:conclusion}

\textbf{Conclusion.} Under low-bit quantization, reasoning collapse is governed by weights that shift relative solution probabilities at decision forks rather than those with the largest numerical error. Without online rotations, aligning block scales to trajectory sensitivity before packing and allocating 2\% BF16 only where hardware scaling leaves concentrated residuals recovers 3-bit reasoning with zero BF16 weights, eliminates mixed precision on three-level HiFloat4, and simultaneously improves accuracy and native speed on single-level MXFP4.

\textbf{Limitations.} This study covers linear weights and dynamic activations; low-bit attention (HiFA4~\citep{dong2026hifa4}) and KV-cache compression are orthogonal. HiFloat4 results come from fake quantization, and Qwen3.5-35B-A3B is evaluated on 3-bit weight-only quantization while native W4A4 MoE kernels remain pending. Diagonal block decoupling enables parallel MoE packing and direct W4A4 support at the cost of a small gap to sequential GPTQ on dense 8B weight-only quantization (Appendix Table~\ref{tab:w3-ablation}). Extending FisherQuant to native W4A4 MoE execution and online RL rollout engines~\citep{mak2026hifloat4} is left for future work.

{\footnotesize
\bibliographystyle{plainnat}
\setlength{\bibsep}{1.8pt plus 0.3pt}
\bibliography{references}
}

\clearpage
\appendix
\numberwithin{table}{section}
\numberwithin{figure}{section}
\numberwithin{equation}{section}

\section{Theoretical Derivations}
\label{app:theory}

\subsection{Proof of Proposition~\ref{prop:kl} and Exactness of Joint Projection Scoring}
\label{app:theory-kl}

\textbf{Sequence-level expansion.} Assume a finite vocabulary and context cap $L_{\max}<\infty$, a finite prompt distribution, common positive support, and locally Lipschitz log-probability Hessians prior to truncation. Differentiating $\sum_y p_\theta(y\mid x)=1$ twice for fixed prompt $x$ gives:
\begin{equation}
  \E[g\mid x]=0,\qquad -\E\!\left[\nabla_\theta^2\log p_\theta(y\mid x)\mid x\right]=\E[gg^\top\mid x]=\Cov_{y\mid x}(g).
  \label{eq:bartlett}
\end{equation}
Because trajectories are sampled from the autoregressive policy $p_\theta(\cdot\mid x)$ rather than ground-truth labels, $\Cov_{y\mid x}(g)$ in Eq.~\eqref{eq:bartlett} equals the exact sequence Fisher matrix rather than the mismatched label-based empirical Fisher~\citep{kunstner2019empirical}. Expanding $\log p_\theta(y\mid x)-\log p_{\theta+d}(y\mid x)$ to second order around $\theta$ and taking expectations yields Equation~\eqref{eq:kl}. For any bounded functional $\phi(x,y)\in[0,1]$, combining total variation distance, Pinsker's inequality $\mathrm{TV}(P,Q)\le\sqrt{\tfrac{1}{2}\KL(P\Vert Q)}$, and Jensen's inequality gives Equation~\eqref{eq:bound}.

\textbf{Single-projection causal interpolation.} Under dynamic activation quantization, the output residual $\Delta Y_{l,t}(x,y_{<t})=Q_A(\widetilde X_{l,t})Q_W(\widetilde W_l)^\top-\widetilde X_{l,t}\widetilde W_l^\top$ depends only on the causal prefix $(x,y_{<t})$. Define the one-parameter causal family $p_\epsilon^{(l)}(y\mid x)$ that replaces only layer $l$'s step-$t$ output by $\widetilde Y_{l,t}+\epsilon\Delta Y_{l,t}$ while keeping all other modules at smoothed BF16. Because $\widetilde X_{l,t}$ depends only on layers $1,\dots,l-1$ and the fixed prefix $(x,y_{<t})$, $\Delta Y_{l,t}$ is independent of $\epsilon$; hence $\sum_y p_\epsilon^{(l)}(y\mid x)\equiv 1$ defines a valid autoregressive distribution for every $\epsilon\in\mathbb{R}$, reducing to single-projection W4A4 at $\epsilon=1$. At $\epsilon=0$, $\partial_\epsilon\log p_\epsilon^{(l)}(y\mid x)|_{\epsilon=0}=z_{qm,l}$ (Eq.~\ref{eq:zqml}). Differentiating $\sum_y p_\epsilon^{(l)}(y\mid x)\equiv 1$ twice at $\epsilon=0$ yields:
\begin{equation}
  \left.\frac{\partial^2}{\partial\epsilon^2}\E_x\,\KL\!\left(p_\theta(\cdot\mid x)\,\Vert\,p_\epsilon^{(l)}(\cdot\mid x)\right)\right|_{\epsilon=0} = \E_x\,\Var_{y\sim p_\theta(\cdot\mid x)}(z_l).
  \label{eq:causal-interp}
\end{equation}
Thus the prompt-centered empirical variance $E_l$ in Eq.~\eqref{eq:knapsack} estimates the local trajectory Fisher curvature (Eq.~\eqref{eq:causal-interp}) along $\Delta Y_l$ while preserving cross-coordinate interactions inside projection $l$ (differing from the unbiased estimator by the constant factor $(M-1)/M$ under equal $M$, leaving rankings invariant).

\subsection{Covariant Curvature Rescaling (Section~\ref{sec:dec1})}
\label{app:covariant}

Under $Y=XW^\top=(XS^{-1})(WS)^\top=\widetilde X\widetilde W^\top$ ($S=\mathrm{diag}(s)$, $s_j>0$), we have $W=\widetilde WS^{-1}$. By the chain rule, $\partial\ell/\partial\widetilde W_{ij}=s_j^{-1}\,\partial\ell/\partial W_{ij}$, scaling every prompt-centered score column-wise by $s_j^{-1}$. Averaging squares gives $\widetilde F_{ij}=F_{ij}/s_j^2$, so the diagonal proxy rescales identically as $\widetilde I_{ij}=I_{ij}/s_j^2$ (while activation-side curvature scales by $s_j^2$).

\section{Implementation Details and Format Specifications}
\label{app:impl}

\textbf{Calibration sets, spectral weights, and eigensolver.}
\begin{itemize}
  \item \emph{Qwen3-8B and DeepSeek-R1-Distill-Llama-8B:} 135 MATH Level~1--2 prompts with 4 sampled responses each (no answer labels). The rank-3 proxy weights the top three squared eigenvectors by their normalized eigenvalues (1, 0.801, 0.673) for INT3, MXFP4 floor, and HiFloat4, and (1, 0.619, 0.529) from a separate extraction of the same 135-prompt set for the nested MXFP4 ceil sweep. The unlabeled eigensolver initializes $\Fzero$ (Eq.~\ref{eq:f0}) from sequence-length and random probe vectors.
  \item \emph{Qwen3.5-35B-A3B:} $Q=512$ held-out MATH prompts yielding $N=4{,}096$ short no-think traces (mean 1,526 tokens, cap $L_{\max}=8{,}192$, $T=1.0$) with 85th-percentile per-prompt Winsorization (cap $2.95\times 10^7$, capping 77 prompts) to suppress energy spikes. Because 90.8\% of curvature lies inside the 4.07\% resident dense core, dual-lift active-subspace Fisher decomposition (DL-ASFD) extracts eigenvectors on the active core (1.00B parameters, 2.89\% of 34.66B; coarse subset $N_c=1{,}536$ across 512 prompts; block Lanczos $b=8$, 2 steps, $m=8$ candidates, lift rank $r=5$) and lifts them to all 34.66B parameters in one forward pass ($>0.99$ cosine similarity on routed experts against full-model exact block Lanczos without outcome seeds).
  \item \emph{Joint output scoring:} 16 calibration prompts $\times$ 4 responses (up to 3,072 tokens including prompt).
\end{itemize}

\textbf{Channel scaling.} For projection groups sharing the same input (QKV, Gate/Up), channel statistics are pooled after concatenation. Writing $m_j=\max_i|W_{ij}|$, the effective weight magnitude in Equation~\eqref{eq:smooth} is:
\begin{equation}
  w_j = \frac{1}{2}\left(m_j + \sqrt{\frac{\sum_i I_{ij}W_{ij}^2}{\sum_i I_{ij}}}\right).
  \label{eq:wj}
\end{equation}
Initial scales are clipped to $[1/32,32]$, normalized by their median, and clipped again. After folding and rounding updated RMSNorm weights to BF16 ($\gamma'$), weight columns are rescaled by $r_j=\gamma_j/\gamma_j'$ and $\widetilde I_{ij}$ covariantly by $r_j^{-2}=(\gamma_j'/\gamma_j)^2$ (with effective weight magnitude $w_j$ from Eq.~\eqref{eq:wj}). Block-search damping uses the global mean $\bar I$ for 4-bit formats and the tensor mean for 35B INT3.

\textbf{Format bit layouts and numerical precision.} For a nonzero block peak $a$, OCP MXFP4 (4.250~bpw: 32 E2M1 values + 1 E8M0 exponent) supports runtime activation rules $\lfloor\log_2 a\rfloor-2$ (floor), $\lceil\log_2(a/6)\rceil$ (ceil), and $\lceil\log_2(a/7)\rceil$ (midmax); Step~2 on weights searches 5 integer E8M0 candidates $\{e_0-2,\dots,e_0+2\}$ around the default floor exponent $e_0=\mathrm{clamp}(\lfloor\log_2 a\rfloor-2,-126,127)$. HiFloat4 is 4.500~bpw (64 4-bit S1P2 values + 32-bit \texttt{8$\times$2$\times$4} metadata: 1 E6M2 base scale, 8 1-bit subgroup scales, and 16 1-bit leaf scales)~\citep{luo2026hifloat4}, testing 7 neighboring legal E6M2 base codes with exact two-level dynamic programming (FQ) or direct rounding after Step~1 (FQ-Smooth). Group-32 affine INT3 (4.00~bpw) evaluates 24 FP16-bias candidates (8 clip widths 0.65--1.06 $\times$ 3 midpoint offsets \texttt{\{-0.08, 0, +0.08\}}); integer zero-point INT3 (3.594~bpw) evaluates 64 candidates (8 widths $\times$ 8 integer zero-points). All Ascend 910B3 runs disable HF32 and internal operator formats for numerical consistency.

\textbf{2\% MXFP4 deployment mask and offline runtime.} For linear BF16 fraction $p$ and low-bit rate $b$, average bit-width is $(1-p)b+16p$. The Apple M5 Pro 2\% layout retains 138,412,032 of 6,945,767,424 linear weights (1.993\%, \texttt{4.484 bpw}) across 30 attention projections (0-indexed): \texttt{k\_proj} at layers \texttt{7, 9, 11--13, 15--24, 28, 29} (17), \texttt{v\_proj} at layers \texttt{10, 12, 14, 16--24} (12), and \texttt{q\_proj} at layer \texttt{21} (1). Figure~\ref{fig:overview}(a) plots matched ceil joint residual curvature (peak $11.7\times$ MXFP4 ceil mean at \texttt{L14.v\_proj}) versus HiFloat4 ($3.4\times$ on the same scale, $8.3\times$ its own mean); under floor, corresponding peaks are $13.9\times$ (HiFloat4: $3.1\times$). On 8 accelerators, curvature extraction takes 3.9~min (Qwen3-8B) and 11.8~min (35B-A3B); joint MXFP4 scoring emits both floor and ceil rankings in 45--60~s; HiFloat4 packing takes 92~s (FQ-Smooth) or 140~s (FQ); 35B INT3 packs in under 11~min on a single card.

\textbf{Baseline reproduction and statistical tests.} RHT-32 applies fixed-seed block-32 randomized Hadamard transforms to 4 linear input sites; FlatQuant trains channel scales and Kronecker factors ($64\times 64$, $96\times 128$) for 120 Adam steps (\texttt{lr=0.02}) on 64 sequences; MR-GPTQ collects Hessians (\texttt{percdamp=0.01}) in RHT-32 space over 64 sequences and performs sequential E8M0 search (1.8~hours). Paired 95\% CIs jointly resample the 60 problem means 20,000 times, and $p$-values come from 10,000 two-sided problem-level paired permutation tests (zero extreme draws reported as $p<10^{-4}$).

\clearpage
\section{Extended Benchmarks, Ablations, and Paired Length Analysis}
\label{app:extended}
{\setlength{\intextsep}{5pt}
\setlength{\textfloatsep}{6pt}
\setlength{\floatsep}{5pt}
\setlength{\abovecaptionskip}{3pt}
\setlength{\belowcaptionskip}{2pt}
\renewcommand{\arraystretch}{0.88}

\subsection{DeepSeek-R1-Distill-Llama-8B Cross-Family Transfer}
\label{app:llama}

\begin{table}[htbp]
\centering
\caption{\textbf{Cross-family transfer on DeepSeek-R1-Distill-Llama-8B (native 32K AIME $60\times 4$ and 16K MATH-500 $500\times 2$).} W4A4 uses MXFP4 (floor); mixed-precision rows keep 4\% BF16.}
\label{tab:llama}
\small
\setlength{\tabcolsep}{8pt}
\begin{tabular}{lrrrrr}
\toprule
Method & bpw & AIME Pass@1 $\uparrow$ & Vote@4 $\uparrow$ & Trunc.\ (\%) $\downarrow$ & MATH-500 $\uparrow$ \\
\midrule
BF16 Base & 16.00 & 42.92 & 53.3 & 9.2 & 79.7 \\
MXFP4 RTN & 4.25 & 15.42 & 20.0 & 39.6 & 69.3 \\
SmoothQuant & 4.25 & 20.83 & 30.0 & 32.5 & 69.7 \\
SQ + ActMag (4\%) & 4.72 & 21.67 & 26.7 & 17.5 & 72.3 \\
\textbf{MXFP4 FQ} & \textbf{4.25} & \textbf{23.33} & \textbf{31.7} & 25.0 & \textbf{73.4} \\
\textbf{MXFP4 FQ-H (4\%)} & \textbf{4.72} & \textbf{29.17} & \textbf{36.7} & \textbf{9.6} & \textbf{76.7} \\
\midrule
Symmetric INT3 & 3.50 & 15.00 & 20.0 & 56.3 & 66.0 \\
\textbf{Affine INT3 FQ} & \textbf{4.00} & \textbf{32.50} & \textbf{40.0} & \textbf{20.8} & \textbf{76.3} \\
\bottomrule
\end{tabular}
\end{table}

Table~\ref{tab:llama} shows that the same elementary-math calibration pipeline transfers to Llama-3-based reasoning models without retuning: MXFP4 FQ-H cuts truncation from 39.6\% back to the BF16 baseline (9.6\%) and raises AIME Pass@1 by +13.8~pp over RTN, while Affine INT3 FQ adds +17.5~pp over INT3-Sym.

\subsection{Qwen3-8B Weight-Only Ablations and Fisher-GPTQ}
\label{app:w3-ablation}

\begin{table}[htbp]
\centering
\caption{\textbf{Qwen3-8B 3-bit and 4-bit weight-only ablations (native 32K AIME, $60\times 8$), separating zero-target-domain (MATH) and target-domain (AIME) calibration.}}
\label{tab:w3-ablation}
\small
\setlength{\tabcolsep}{6pt}
\resizebox{\textwidth}{!}{%
\begin{tabular}{llrrrr}
\toprule
Method & Calibration & bpw & Prefix KL $\downarrow$ & Pass@1 (Vote@8) $\uparrow$ & Trunc.\ (\%) $\downarrow$ \\
\midrule
Symmetric INT3 & None & 3.50 & 0.4355 & 7.71 (23.3) & 79.2 \\
Affine RTN & None & 4.00 & 0.2088 & 20.21 (30.0) & 76.3 \\
Affine MSE (unweighted) & None & 4.00 & 0.1997 & 34.17 (45.0) & 44.2 \\
FQ, integer zero-point & MATH (no AIME) & 3.59 & 0.1057 & 52.71 (63.3) & 7.9 \\
\textbf{Affine FQ} & \textbf{MATH (no AIME)} & \textbf{4.00} & \textbf{0.0619} & \textbf{62.29 (75.0)} & \textbf{12.9} \\
FQ pure 4-bit (W4A16) & MATH (no AIME) & 4.25 & 0.0476 & 60.42 (73.3) & 9.0 \\
\midrule
\multicolumn{6}{l}{\emph{Target-domain (AIME) calibration reference}} \\
Uncentered 2K window grad.\ diag. & AIME & 4.00 & 0.0566 & 60.42 (75.0) & 12.9 \\
AWQ (2.8 min) & AIME & 3.59 & 0.0655 & 62.50 (76.7) & 16.0 \\
\textbf{Affine FQ (prompt-centered diag.)} & \textbf{AIME} & \textbf{4.00} & \textbf{0.0550} & \textbf{65.21 (76.7)} & \textbf{14.0} \\
GPTQ (37.4 min, sequential inv.) & AIME & 3.59 & 0.0398 & 69.17 (78.3) & 6.3 \\
Fisher-GPTQ (range clip in Cholesky) & AIME & 3.59 & 0.0338 & 63.33 (75.0) & 16.9 \\
\bottomrule
\end{tabular}%
}
\end{table}

On the matched \texttt{4.00 bpw} AIME-calibrated grid, 4K prompt-centered weighting outperforms uncentered 2K window gradients (65.21\% vs.\ 60.42\%, $+4.79$~pp, $p=0.0966$). Sequential GPTQ reaches 69.17\%. However, \emph{naive Cholesky hybridization fails}: embedding trajectory-weighted group clipping inside GPTQ's Cholesky error propagation (Fisher-GPTQ) forces the error compensator to push clipping residuals along $H_X^{-1}$ directions, causing the two objectives to conflict, deepening high-entropy fork collapse ($\Delta H=-0.1168$ vs.\ $-0.0865$ nats for standard GPTQ), and more than doubling truncation (16.9\% vs.\ 6.3\%) despite lower average Prefix KL.

\subsection{Hyperparameter Robustness, Small-Capacity Control, and Paired Length Analysis}
\label{app:robustness}

\textbf{Hyperparameter stability and small-capacity floor (Qwen3-8B / Qwen3-0.6B).}
\begin{itemize}
  \item \emph{Damping $\lambda$:} across $\lambda\in[0,0.20]$, the prefix forward KL of 3-bit AIME-calibrated Qwen3-8B varies by less than 1.1\% (\texttt{0.0550--0.0556}; \texttt{0.0573} at $\lambda=1.0$).
  \item \emph{Rank $K$ and trajectory count:} MATH-calibrated Qwen3-8B obtains KL \texttt{0.0694 / 0.0630 / 0.0619} for $K=1,2,3$ ($K=1$ already reaches 57.9\% on AIME), and \texttt{0.0572 / 0.0564 / 0.0549} for $N_{\mathrm{traj}}=16,32,64$.
  \item \emph{Small-capacity floor (Qwen3-0.6B, BF16 14.6\%):} pure 4-bit FQ pulls mean length from 18,907 back to 15,666 (baseline 15,326), lowers truncation from 27.7\% to 17.5\%, and halves reflection density (\texttt{33.7}$\to$\texttt{17.1/1k}), while absolute accuracy remains capacity-limited (3.3\% at 0\% BF16, 6.7\% at 1\%).
\end{itemize}

\begin{table}[htbp]
\centering
\caption{\textbf{Paired pre-/post-answer token-length analysis on native 32K AIME.} Computed strictly on the shared subset $N_q$ of problems where both BF16 and the quantized model first hit the reference answer. Solved-uncommitted (\texttt{S-U}) reports the fraction that derive the right answer but fail to commit it.}
\label{tab:post-ans}
\small
\setlength{\tabcolsep}{5pt}
\resizebox{\textwidth}{!}{%
\begin{tabular}{lrllr}
\toprule
Model \& Quantizer & $N_q$ & Pre-Answer (BF16 $\to$ Quant) & Post-Answer (BF16 $\to$ Quant) & S-U (\%) $\downarrow$ \\
\midrule
Qwen3-8B MXFP4 RTN (floor) & 46 & 7,849 $\to$ 10,218 ($+30.2\%$) & 4,357 $\to$ 3,643 ($-16.4\%$) & 9.6 {\footnotesize (base 3.7)} \\
Qwen3-8B INT3-Sym & 18 & 5,194 $\to$ 14,404 ($+177.3\%$) & 3,968 $\to$ 9,880 ($+149.0\%$) & 45.6 {\footnotesize (base 3.7)} \\
Llama-8B MXFP4 RTN (floor) & 25 & 5,914 $\to$ 4,375 ($-26.0\%$) & 3,196 $\to$ 7,597 ($+137.7\%$) & 28.9 {\footnotesize (base 19.5)} \\
35B-A3B INT3-Sym & 34 & 5,058 $\to$ 8,278 ($+63.7\%$) & 8,240 $\to$ 16,628 ($+101.8\%$) & 44.1 {\footnotesize (base 4.7)} \\
35B-A3B Affine INT3 MSE & 53 & 6,996 $\to$ 9,359 ($+33.8\%$) & 8,667 $\to$ 12,901 ($+48.9\%$) & 16.9 {\footnotesize (base 4.7)} \\
\textbf{35B-A3B Affine INT3 FQ} & \textbf{55} & 7,049 $\to$ 8,566 ($+21.5\%$) & \textbf{9,039 $\to$ 9,121 ($+0.9\%$)} & \textbf{4.9} {\footnotesize (base 4.7)} \\
\bottomrule
\end{tabular}%
}
\end{table}

\section{Layerwise Interventions, Dual-Axis Analysis, and Ranking Ablation}
\label{app:diag}

\subsection{Layerwise Quantization Interventions and Closure Probes}
\label{app:layerwise}

\begin{table}[htbp]
\centering
\caption{\textbf{Layerwise INT3-Sym interventions on Qwen3-8B (32K AIME $60\times 4$ + 100 clean closing-prefix probes; top two rows quantize 12 layers, bottom two quantize 24).} Refl./1k counts standard self-reflection cue words per 1,000 generated tokens.}
\label{tab:layerwise}
\footnotesize
\setlength{\tabcolsep}{4.5pt}
\begin{tabular}{lrrrrr}
\toprule
Quantized Layers & Probe $P(\thinkclose)$ & Pass@1 (\%) $\uparrow$ & Close (\%) $\uparrow$ & Trunc.\ (\%) $\downarrow$ & Refl.\ / 1k tok \\
\midrule
\texttt{L24--35} (deep only) & 1.000 & 70.00 & 88.8 & 12.9 & 11.6 \\
\texttt{L0--11} (shallow only) & 0.895 & 63.75 & 90.4 & 10.4 & 13.3 \\
\texttt{L12--35} (protect shallow) & 1.000 & 20.83 & 42.5 & 62.9 & 12.4 \\
\texttt{L0--23} (protect deep) & 0.900 & 15.42 & 41.3 & 59.2 & 26.0 \\
\bottomrule
\end{tabular}
\end{table}

Table~\ref{tab:layerwise} isolates the dissociation between static recognition and free generation: quantizing the last 24 layers (\texttt{L12--35}) keeps the clean-prefix \thinkclose{} probe at 1.000 yet collapses free-generation closure to 42.5\%, whereas quantizing only \texttt{L0--11} lowers the probe to 0.895 without harming closure (90.4\%).

\subsection{Dual-Axis Fidelity Analysis}
\label{app:dual-axis}

\begin{table}[htbp]
\centering
\caption{\textbf{Dual-axis analysis of Qwen3-8B W4A4 MXFP4 (32 MMLU traces vs.\ 32 AIME 4K traces; FP32 reference, matching Figure~\ref{fig:ablation}(a)).} Closer to 0 is better across all columns.}
\label{tab:dual-axis}
\small
\setlength{\tabcolsep}{6pt}
\resizebox{\textwidth}{!}{%
\begin{tabular}{lrrrr}
\toprule
W4A4 Config & Non-Math KL & AIME High-Ent.\ KL & Non-Math High-Ent.\ $\Delta H$ & AIME High-Ent.\ $\Delta H$ \\
\midrule
RTN (floor) & 0.2887 & 0.8236 & $-0.1165$ & $-0.1859$ \\
RHT-32 (block rot., floor) & 0.2512 & 0.7272 & $-0.1658$ & $-0.1261$ \\
SmoothQuant (floor) & 0.2351 & 0.6695 & $-0.0807$ & $-0.1705$ \\
SQ + unweighted 5-exp (floor) & 0.2132 & 0.5806 & $-0.0708$ & $-0.1198$ \\
SQ + ActMag (4\%, floor) & 0.2360 & 0.6901 & $-0.0870$ & $-0.1849$ \\
SQ + unw.\ 5-exp + joint rank (4\%, floor) & 0.1867 & 0.4965 & $-0.1506$ & $-0.1438$ \\
FQ pure 4-bit (floor) & 0.1757 & 0.4831 & $-0.0271$ & $-0.0123$ \\
\textbf{FQ-H (4\%, floor)} & \textbf{0.1659} & \textbf{0.4356} & \textbf{$-0.0209$} & \textbf{$-0.0209$} \\
\textbf{FQ-H 2\% rec.\ (ceil, 30 proj.)} & \textbf{0.1577} & \textbf{0.4473} & \textbf{$-0.0507$} & \textbf{$-0.0396$} \\
\textbf{FQ-H 4\% (ceil, 37 proj.)} & \textbf{0.1484} & \textbf{0.4013} & \textbf{$-0.0974$} & \textbf{$-0.0673$} \\
\bottomrule
\end{tabular}%
}
\end{table}

Table~\ref{tab:dual-axis} shows that FQ-H improves short-chain non-math KL and long-chain high-entropy fork KL simultaneously; under the same 4\% floor budget, replacing ActMag with FQ-H cuts both metrics by 30\% and 37\%.

\subsection{Projection-Ranking Ablation at Fixed Budget}
\label{app:ranking-ablation}

\begin{table}[htbp]
\centering
\caption{\textbf{Projection-ranking ablation on Qwen3-8B MXFP4 at a fixed 4\% BF16 budget (\texttt{4.72 bpw}).} Each pair holds the activation rule and fitted low-bit weights strictly identical.}
\label{tab:ranking-ablation}
\small
\setlength{\tabcolsep}{5pt}
\begin{tabular}{llrrrr}
\toprule
Activation Rule & Ranking Criterion & Prefix KL $\downarrow$ & Pass@1 $\uparrow$ & Vote@8 $\uparrow$ & Trunc.\ (\%) \\
\midrule
floor & Diagonal weight error & 0.0919 & 58.75 & 71.7 & 10.4 \\
floor & \textbf{Joint output residual (Eq.~\ref{eq:knapsack})} & \textbf{0.0912} & \textbf{59.38} & \textbf{76.7} & 12.1 \\
\midrule
ceil & Diagonal weight error & 0.0826 & 60.00 & 73.3 & 7.9 \\
ceil & \textbf{Joint output residual (Eq.~\ref{eq:knapsack})} & \textbf{0.0745} & \textbf{62.50} & \textbf{75.0} & 9.2 \\
\bottomrule
\end{tabular}
\end{table}

Across both activation rules at identical 4\% BF16 budgets (Table~\ref{tab:ranking-ablation}), joint output-residual ranking (Eq.~\ref{eq:knapsack}) lowers Prefix KL and raises AIME Pass@1 and Vote@8 over diagonal weight-error ranking.
}

\end{document}